\documentclass[letterpaper]{article} 

\usepackage[preprint]{aaai2027}

\usepackage[hyphens]{url}  
\usepackage{graphicx} 
\usepackage{natbib}  
\usepackage{caption} 
\usepackage{algorithm}

\usepackage{newfloat}
\usepackage{listings}
\DeclareCaptionStyle{ruled}{labelfont=normalfont,labelsep=colon,strut=off} 
\floatstyle{ruled}
\newfloat{listing}{tb}{lst}{}
\floatname{listing}{Listing}

\usepackage{booktabs}

\usepackage{amsmath,amsfonts,bm}
\def\ra{{\textnormal{a}}}

\def\rva{{\mathbf{a}}}
\def\rve{{\mathbf{e}}}
\def\rvs{{\mathbf{s}}}

\def\rvx{{\mathbf{x}}}

\def\vtheta{{\bm{\theta}}}

\def\ve{{\bm{e}}}
\def\vg{{\bm{g}}}

\def\vv{{\bm{v}}}
\def\vw{{\bm{w}}}

\def\mA{{\bm{A}}}
\def\mB{{\bm{B}}}
\def\mC{{\bm{C}}}

\def\mF{{\bm{F}}}
\def\mG{{\bm{G}}}
\def\mH{{\bm{H}}}
\def\mI{{\bm{I}}}

\def\mK{{\bm{K}}}

\def\mM{{\bm{M}}}

\def\mP{{\bm{P}}}
\def\mQ{{\bm{Q}}}
\def\mR{{\bm{R}}}
\def\mS{{\bm{S}}}

\def\gA{{\mathcal{A}}}

\def\gE{{\mathcal{E}}}

\def\gI{{\mathcal{I}}}

\def\gL{{\mathcal{L}}}
\def\gM{{\mathcal{M}}}
\def\gN{{\mathcal{N}}}
\def\gO{{\mathcal{O}}}

\def\gS{{\mathcal{S}}}

\newcommand{\E}{\mathbb{E}}

\def\sP{{\mathbb{P}}}

\def\sR{{\mathbb{R}}}

\usepackage{xcolor}
\usepackage{algpseudocode}
\usepackage{amsthm}
\usepackage{amssymb}
\usepackage{mathtools}
\usepackage{booktabs}
\usepackage{multirow}
\usepackage{comment}

\newtheorem{proposition}{Proposition}
\newtheorem{assumption}{Assumption}
\newtheorem{lemma}{Lemma}
\newtheorem{theorem}{Theorem}

\usepackage{color}

\definecolor{DarkRed}{RGB}{139,0,0}
\definecolor{DarkGreen}{RGB}{0,100,0}
\definecolor{DarkBlue}{RGB}{0,0,139}
\newcommand{\kpgcolor}[1]{\textcolor{DarkRed}{#1}}
\newcommand{\koalacolor}[1]{\textcolor{DarkBlue}{#1}}

\title{Kalman-Based Policy Optimization Algorithms: Theory, Convergence, and Empirical Comparisons}
\author{
    Hossein Abdi, \textsuperscript{} 
    Parsa Ghezelbash,
    Angelo Cangelosi,
    Mingfei Sun
}
\affiliations{
    \textsuperscript{}Department of Computer Science, The University of Manchester\\

    hossein.abdi@manchester.ac.uk, parsaghezelbash04@gmail.com,
    angelo.cangelosi@manchester.ac.uk, mingfei.sun@manchester.ac.uk
}

\begin{document}

\maketitle

\begin{abstract}
The Kalman filter has recently been shown to be equivalent to the online natural gradient descent, a second-order optimization method that leverages curvature information to accelerate learning. Despite this connection, existing work on Kalman-based second-order optimization in reinforcement learning has been restricted to value-function training, leaving policy optimization with Kalman filtering largely unexplored. In this paper, we study two distinct formulations of Kalman-based policy optimization: \textbf{\koalacolor{KOALA}} and \textbf{Kalman Policy Gradient (\kpgcolor{KPG})}. 
We systematically compare these two formulations from theoretical, convergence, and empirical perspectives.
On the theoretical side, we prove that the KPG formulation recovers the online natural policy gradient method, whereas the KOALA formulation does not. On the convergence side, we establish global convergence guarantees for both methods, with KPG achieving a sample complexity of $\gO(\varepsilon^{-3})$ and KOALA requiring $\gO(\varepsilon^{-4})$ to reach an $\varepsilon$-global optimality gap (up to function approximation bias). On the empirical side, we evaluate both algorithms on a diverse set of MuJoCo continuous-control benchmarks. Our results show that KPG outperforms KOALA on 7 out of 8 tasks and achieves competitive performance against strong first- and second-order baselines, including TRPO, PPO, Online-NPG, and K-FAC. Together, our theoretical, convergence, and empirical findings establish KPG as a principled and effective Kalman-based formulation for policy optimization, compared with KOALA.
\end{abstract}


\section{Introduction}
\label{sec:introduction}

Policy gradient (PG) methods are a cornerstone of modern reinforcement learning (RL) \citep{sutton1999policy}. Among them, natural policy gradient (NPG) \citep{kakade2001natural} and its scalable variants, such as TRPO \citep{schulman2015trust}, have demonstrated that incorporating Fisher curvature information through gradient preconditioning leads to more stable and sample-efficient policy optimization \citep{liu2020improved}.

A parallel line of work in supervised learning has established a connection between the natural gradient descent (NGD) and the Kalman filter—a recursive Bayesian estimator that updates a system's state estimate as new observations arrive. Specifically, under appropriate probabilistic modeling assumptions, recursive Kalman updates on the model parameters are equivalent to an online natural gradient descent \citep{ollivier2018online}. This equivalence is particularly attractive because the Kalman filter provides a recursive mechanism for estimating and incorporating curvature information, thereby avoiding the explicit construction and inversion of a preconditioning matrix (Fisher).

This connection naturally raises the question of whether a similar relationship holds in the RL setting. Existing applications of Kalman-based optimization in RL have been largely confined to value-function estimation, including Kalman temporal differences \citep{geist2010kalman} and Kalman-based value tracking \citep{shashua2020kalman}. In contrast, its application to direct policy optimization remains largely unexplored.
In particular, it is unclear whether any Kalman-based formulation for updating the policy parameters can recover the online natural policy gradient.

In this paper, we investigate two Kalman-based formulations for direct policy optimization. The first is \textbf{\koalacolor{KOALA}}, a Kalman-based optimization algorithm originally proposed for supervised learning by \citet{davtyan2022koala, xia2026koala++}. 
KOALA treats the training loss as a noisy observation of a reference optimum and applies Kalman filtering to recursively estimate the network parameters from these noisy loss signals. 
We adapt this formulation to the policy optimization setting. The second is \textbf{Kalman Policy Gradient (\kpgcolor{KPG})} \citep{abdi2026kpg}, a new Kalman-based formulation designed specifically for policy optimization.
In the KPG formulation, the batch of advantages is treated as the innovation vector, and the batch of score functions as the observation matrix.
We subsequently analyze both formulations along three dimensions: theoretical properties, convergence guarantees, and empirical performance.

On the theoretical side, we characterize the relationship between the two formulations and the online natural policy gradient. In particular, we show that KPG formulation recovers the online natural policy gradient exactly, whereas KOALA does not, despite their shared Kalman-filter origin.
This difference arises because KOALA reduces the batch to a scalar loss and thereby loses per-sample information, which distorts the preconditioning metric. In contrast, KPG preserves per-sample information and recovers the Fisher information matrix as its preconditioner.
We further establish global convergence guarantees for both methods, showing that KPG achieves a sample complexity of $\gO(\varepsilon^{-3})$ to reach an $\varepsilon$-global optimality gap (up to function approximation bias), compared to $\gO(\varepsilon^{-4})$ for KOALA. We complement these theoretical and convergence results with an extensive empirical evaluation on a diverse set of MuJoCo continuous-control benchmarks, where KPG is shown to perform competitively with strong baselines, including TRPO \citep{schulman2015trust}, PPO \citep{schulman2017proximal}, Online-NPG \citep{kakade2001natural}, and K-FAC \citep{martens2015optimizing, wu2017scalable}, while KOALA exhibits comparatively weaker performance in these settings.


\noindent Throughout the paper, we use \koalacolor{blue} to highlight content specific to KOALA and \kpgcolor{red} to highlight content specific to KPG.

\section{Related Work}
\label{sec:related}

\paragraph{Kalman Filtering and Natural Gradient Optimization.}

The Extended Kalman Filter (EKF) was originally developed as a recursive state estimator in control theory \citep{welch1995introduction}, and has since been shown to possess a deep connection to information-geometric optimization. Specifically, \citet{ollivier2018online} demonstrated that applying an EKF to neural network parameters—for classification and regression tasks—yields an online procedure that is formally equivalent to natural gradient descent.
Building on this connection, a growing body of work has applied Kalman filtering to develop practical optimization algorithms for large-scale models, including large language and vision models \citep{abdi2024loko, chang2022diagonal, chang2023low}, vision-language models such as CLIP \citep{abdi2025bayesian}, gradient-regularized Kalman methods \citep{dash2026gradient}, and the KOALA family of optimizers \citep{davtyan2022koala, xia2026koala++}.
Despite this progress, it remains unclear how Kalman-based optimization relates to policy gradient methods in RL tasks. In particular, it remains unknown whether the online natural policy gradient can be recovered by any Kalman-based formulation for policy parameter updates. In this work, we address this gap by analyzing two different Kalman-based formulations for policy optimization.


\paragraph{Kalman Filter in Reinforcement Learning.}

Applications of the Kalman filter in reinforcement learning have primarily focused on value estimation and uncertainty tracking. The Kalman Temporal Differences (KTD) framework \citep{geist2009kalman, geist2010kalman} formulates value estimation as a filtering problem, showing that temporal-difference errors can be minimized through Kalman-style recursive updates. Subsequent work extended this perspective to deep reinforcement learning, introducing deep robust Kalman filters \citep{shashua2017deep} and later Kalman-based methods for trust-region value approximation \citep{shashua2019trust, shashua2020kalman}. More recent studies have further improved the efficiency of value tracking \citep{shih2024fast} and explored causal filtering approaches for more stable value estimation \citep{he2026online}.
Despite these advances, this line of work has focused mostly on \textit{value function approximation}, while the direct use of Kalman filtering for \textit{policy parameter optimization} remains largely unexplored, particularly from the perspectives of theoretical analysis, convergence guarantees, and sample complexity. To the best of our knowledge, KPG \citep{abdi2026kpg} is the only approach that directly applies Kalman filtering to policy optimization. The idea underlying KOALA \citep{davtyan2022koala, xia2026koala++}, originally developed for supervised learning, can also be adapted to this setting. Motivated by this gap, we consider both formulations for comparison and provide a rigorous theoretical analysis, convergence guarantees with sample complexity bounds, and empirical evaluation.

\section{Preliminaries and Background}
\label{sec:preliminaries}

\subsection{Problem Statement}
\label{subsec:problem}

We formalize the sequential decision-making problem as a Markov Decision Process (MDP) $\gM = \langle \gS, \gA, \sP, r, \rho, \gamma \rangle$ \citep{bellman1957markovian}, where $\gS \subseteq \sR^{d_s}$ and $\gA \subseteq \sR^{d_a}$ are the state and action spaces, $\sP(\rvs_{t+1} \mid \rvs_t, \rva_t)$ gives the transition probabilities over next states, $r(\rvs_t, \rva_t) \in [-R_{\max}, R_{\max}]$ is a bounded reward function, $\rho$ is the distribution of the starting state, and $\gamma \in [0,1)$ discounts future rewards. The agent begins at a state $\rvs_0 \sim \rho$ and, at every step $t$, chooses an action $\rva_t \sim \pi(\cdot \mid \rvs_t)$ according to some policy $\pi$, receives a reward $r_t = r(\rvs_t, \rva_t)$, and transitions to a new state $\rvs_{t+1} \sim \sP(\cdot \mid \rvs_t, \rva_t)$; this process repeats over time. Learning proceeds by searching within a parameterized policy class $\{\pi_\vtheta \mid \vtheta \in \sR^n\}$ for the parameters $\vtheta$ that maximize the expected sum of discounted rewards (expected return) accumulated along the resulting trajectories.

\subsection{Natural Policy Gradient}
\label{subsec:npg}

The policy gradient (PG) theorem \citep{sutton1998reinforcement,agarwal2021theory} shows that the gradient of the expected return can be expressed as:
\begin{equation}
\label{eq:policy_gradient}
\nabla_{\theta} J(\vtheta) = \frac{1}{1 - \gamma} \mathbb{E}_{\rvs \sim d_\rho^{\pi_\theta}, \rva \sim \pi_\theta} \left[ \nabla_{\theta} \log \pi_{\theta}(\rva|\rvs) A^{\pi_\theta}(\rvs, \rva) \right],
\end{equation}
where $d_\rho^{\pi_\theta}(\rvs)$ denotes the normalized discounted state-visitation measure associated with policy $\pi_\theta$ and initial-state distribution $\rho$, and $A^{\pi_\theta}(\rvs,\rva) = Q^{\pi_\theta}(\rvs,\rva) - V^{\pi_\theta}(\rvs)$ is the advantage function.
The natural policy gradient rescales the update with the Moore--Penrose pseudo-inverse of the Fisher information matrix (FIM):
\begin{subequations}
\begin{align}
\label{eq:npg}
    \vtheta_{i} &= \vtheta_{i-1} + \eta_i \cdot \mF_\rho^\dagger(\vtheta_{i-1}) \nabla_{\theta} J(\vtheta_{i-1}), \\
    \mF_\rho(\vtheta) &= \mathbb{E}_{\rvs \sim d_\rho^{\pi_\theta}, \rva \sim \pi_\theta} \left[ \nabla_{\theta} \log \pi_{\theta}(\rva|\rvs) \nabla_{\theta} \log \pi_{\theta}(\rva|\rvs)^\top \right],
\end{align}
\end{subequations}
with $\eta_i$ the step size at iteration $i$.

In practice, we instead form sample-based approximations at each iteration $i$ using $N$ on-policy transitions $\{(\rvs_{i,j},\rva_{i,j})\}_{j=1}^N$ collected under the current policy $\pi_{\theta_{i-1}}$, paired with advantage estimates $\hat A(\rvs_{i,j},\rva_{i,j})$. This yields the following empirical policy gradient and empirical Fisher information matrix:
\begin{subequations}
\begin{align}
    \hat{\vg}_i &= \frac{1}{N (1 - \gamma)} \sum_{j=1}^N \nabla_\theta \log \pi_{\theta_{i-1}}(\rva_{i,j} \mid \rvs_{i,j}) \hat A(\rvs_{i,j},\rva_{i,j}), \label{eq:empirical_g} \\
    \hat{\mF}_i &= \frac{1}{N} \sum_{j=1}^N \nabla_\theta \log \pi_{\theta_{i-1}}(\rva_{i,j} | \rvs_{i,j}) \nabla_\theta \log \pi_{\theta_{i-1}}(\rva_{i,j} | \rvs_{i,j})^\top. \label{eq:empirical_f}
\end{align}
\end{subequations}

\paragraph{Online NPG.}
The online version of NPG replaces preconditioner with an exponential moving average of empirical Fisher matrices, which incorporates past curvature information and reduces estimation noise. Given coefficients $\beta_i\in(0,1]$, step sizes $\eta_i$ and an initial positive definite matrix $\bar{\mF}_0$, the updates are
\begin{equation}
\label{eq:online_npg}
\bar{\mF}_i=(1-\beta_i)\,\bar{\mF}_{i-1}+\beta_i\,\hat{\mF}_i,\quad
\vtheta_i=\vtheta_{i-1}+\eta_i \cdot \bar{\mF}_i^{-1}\hat{\vg}_i .
\end{equation}


\section{Methodology}
\label{sec:methodology}

\subsection{\koalacolor{KOALA} Policy Optimization}
\label{subsec:koala-pg}

%
Following \citep{davtyan2022koala, xia2026koala++}, KOALA formulates optimization as a state-estimation problem by treating the objective function value as a noisy observation and recursively estimating the optimal parameters using a Kalman filter. To apply this framework to policy optimization, we construct a surrogate loss whose minimization is equivalent to maximizing the policy objective.
%
The estimator $\hat{\vg}_i$ in Equation (\ref{eq:empirical_g}) is obtained by differentiating a surrogate objective. To match the minimization convention used by the KOALA optimizer, we recast policy optimization as minimizing the corresponding surrogate loss:
\begin{equation}
    \hat \gL_i = -\frac{1}{N (1 - \gamma)} \sum_{j=1}^N \log \pi_{\theta_{i-1}}(\rva_{i,j} \mid \rvs_{i,j}) \hat{A}_{i,j},
    \label{eq:empirical_loss} 
\end{equation}
where $\hat{A}_{i,j}$ is shorthand for $\hat A(\rvs_{i,j},\rva_{i,j})$.
Following Theorem 1 of the KOALA convergence analysis \citep{davtyan2022koala}, we define the target loss as $\hat \gL_i^{target} = \hat \gL_i - \epsilon_i$, where $\epsilon_i>0$ is KOALA's target loss decrement. Under this formulation, the observation matrix is given by the backpropagated gradient of the surrogate loss in Equation (\ref{eq:empirical_loss}): $\mH_i = \nabla_\theta \hat{\gL}^\top\big|_{\vtheta_{i-1}}.$
The innovation vector is defined as $\rve_i = \hat \gL_i^{target} - \hat \gL_i$.
As in the original KOALA algorithm, the observation noise covariance $\mR_i$ (the scalar $R_i$ for KOALA) is estimated using a running-average scheme, and the process noise covariance is set to $\mQ_i=\mathbf{0}$ \citep{davtyan2022koala}. The complete fading-memory version of KOALA policy optimization procedure is summarized in Algorithm \ref{alg:kpg-koala}.



\begin{algorithm}[!ht]
\caption{Kalman Policy Optimization (\koalacolor{KOALA} / \kpgcolor{KPG})}
\label{alg:kpg-koala}
\begin{algorithmic}[1]
\State \textbf{Input:} $\vtheta_0$, $\mP_0$, batch size $N$, iterations $\gI$, measurement noise $\{\mR_i\}$, process noise $\{\mQ_i\}$.
\vspace{0.5em}
\State \textbf{Hyperparameters:} \kpgcolor{KPG} innovation scaling $\{\kpgcolor{\kappa_i}\}$, \koalacolor{KOALA} target loss decrement ($\koalacolor{\epsilon_i}$), fading memory factors $\{\lambda_i\}$.
\vspace{0.5em}
\For{$i=1,2,\dots,\gI$}
    \State \textbf{Observation:}
    \State Collect $N$ state-action transitions using $\pi_{\theta_{i-1}}$.
    \State Empirical advantages: $\{\hat{A}_{i,1},\dots,\hat{A}_{i,N}\}$.
    
    \State Construct the observation matrix: 
    \begin{subequations}
    \begin{align}
        \label{eq:koala_observation}
        &\koalacolor{\mathrm{KOALA:}} \quad \koalacolor{\mH_i} \koalacolor{= \nabla_\theta \hat{\gL}^\top\big|_{\vtheta_{i-1}}} \\
        \label{eq:kpg_observation}
        &\kpgcolor{\mathrm{KPG:}} \; \kpgcolor{\mH_i} \kpgcolor{= \frac{1}{N}
        \begin{bmatrix}
            \nabla_\theta \log\pi_{\theta_{i-1}}(\rva_{i,1}\mid \rvs_{i,1})^\top \\
            \vdots \\
            \nabla_\theta \log\pi_{\theta_{i-1}}(\rva_{i,N}\mid \rvs_{i,N})^\top
        \end{bmatrix}}
    \end{align}
    \end{subequations}
    
    \State Construct the innovation vector:
    \begin{subequations}
    \begin{align}
    \label{eq:koala_innovation}
    &\koalacolor{\mathrm{KOALA:}} \quad \koalacolor{ \rve_i} \koalacolor{= \hat \gL_i^{target} - \hat \gL_i} \\
    \label{eq:kpg_innovation}
    &\kpgcolor{\mathrm{KPG:}} \quad \kpgcolor{\rve_i} \kpgcolor{=\frac{\kappa_i}{N(1-\gamma)}\begin{bmatrix}\hat{A}_{i,1}\\ \vdots \\ \hat{A}_{i,N}\end{bmatrix}}
    \end{align}
    \end{subequations}
 
    \State \textbf{Prediction Phase:}
    \begin{equation}
    \label{eq:covariance_predict}
    \mP_{i|i-1} = \dfrac{1}{1-\lambda_i}(\mP_{i-1} + \mQ_i)
    \end{equation}
    
    \State \textbf{Update Phase:}
    \State Compute the Kalman gain:
    \begin{equation}
    \label{eq:kalman_gain}
    \mK_i = \mP_{i|i-1}\mH_i^\top\left(\mH_i \mP_{i|i-1}\mH_i^\top + \mR_i\right)^{-1}
    \end{equation}
    \State Update the policy parameters:
    \begin{equation}
    \label{eq:update_parameter}
    \vtheta_i = \vtheta_{i-1} + \mK_i \rve_i
    \end{equation}
    \State Compute the posterior covariance:
    \begin{equation}
    \label{eq:covariance_update}
    \mP_i = \mP_{i|i-1} - \mK_i \mH_i \mP_{i|i-1}
    \end{equation}
\EndFor
\end{algorithmic}
\end{algorithm}

\subsection{\kpgcolor{KPG}: Kalman Policy Gradient}
\label{subsec:kpg}

KOALA considers the empirical loss, averaged over the mini-batch, as the observation of the Kalman filter. This averaging step compresses the batch into a single scalar, which can discard useful information. KPG addresses this limitation by treating the entire batch of data as the observation, rather than its average.
Specifically, the empirical advantage estimates obtained from trajectory rollouts are treated as noisy observations and form the innovation vector $\rve_i \in \mathbb{R}^N$, and the observation matrix $\mH_i \in \mathbb{R}^{N \times n}$ is constructed by concatenating the corresponding policy score functions, as defined in Equations (\ref{eq:kpg_observation}) and (\ref{eq:kpg_innovation}).
%
%
The hyperparameter $\kappa_i$ in Equation (\ref{eq:kpg_innovation}) controls the step size through scaling of the innovation vector.
KPG assumes the observation noise covariance $\mR_i=\frac{1}{N}\mI_N$ and zero process noise, $\mQ_i=\mathbf{0}$. In addition, KPG uses a fading-memory factor $\lambda_i \in [0, 1)$. This factor controls how much past data affects the current estimate. During the prediction step, the prior covariance matrix $P_{i \mid i-1}$ is scaled by $(1 - \lambda_i)^{-1}$. As a result, the algorithm stays responsive to new curvature information instead of relying too heavily on past data.
Algorithm \ref{alg:kpg-koala} details the full KPG procedure.


\section{Theoretical Analysis}
\label{sec:theoretical}

In this section, we provide a structural analysis of the update mechanisms underlying the two Kalman-based policy optimization frameworks.
We first demonstrate that the KPG formulation exactly recovers the Online NPG update.
We then develop intuition using a symbolic analytical toy example to show how the KOALA formulation distorts the underlying preconditioner metric and consequently produces an update direction that deviates fundamentally from the natural policy gradient.


\subsection{\kpgcolor{KPG} -- NPG Equivalence}
\label{subsec:kpg-equivalence}

To begin, we consider the information form of the Kalman filter for covariance update and Kalman gain under the assumption that $\mQ_i=\mathbf{0}$ \citep{anderson2005optimal}:
\begin{subequations}
\begin{align}
\label{eq:inf_k}
\mK_i &= \mP_i \mH_i^\top \mR_i^{-1} \\
\label{eq:inf_p}
\mP_i^{-1} &= (1-\lambda_i) \mP_{i-1}^{-1} + \mH_i^\top \mR_i^{-1} \mH_i.
\end{align}
\end{subequations}
For \kpgcolor{KPG}, substituting the observation matrix $\mH_i$ from Equation (\ref{eq:kpg_observation}) and $\mR_i = \frac{1}{N} \mI_N$:
\begin{equation}
\label{eq:hrh_kpg}
\kpgcolor{\mH_i^\top \mR_i^{-1} \mH_i = \frac{1}{N} \sum_{j=1}^N \nabla_\theta \log \pi_{i,j} \nabla_\theta \log \pi_{i,j}^\top = \hat{\mF}_i},
\end{equation}
where $\pi_{i,j}$ denotes $\pi_{\theta_{i-1}}(\rva_{i,j} \mid \rvs_{i,j})$. This recovers the definition of the empirical Fisher matrix in Equation ($\ref{eq:empirical_f}$). Consequently, the Equation ($\ref{eq:inf_p}$) maps exactly to $\mP_i^{-1} = (1-\lambda_i) \mP_{i-1}^{-1} + \hat{\mF}_i$. Imposing the scaling relation $\bar{\mF}_i = \beta_i \mP_i^{-1}$, and setting $1 - \lambda_i = \beta_{i-1}/{\beta_i} - \beta_{i-1}$, the equation can be written as:
\begin{equation*}
    \bar{\mF}_i = (1-\beta_i)\bar{\mF}_{i-1} + \beta_i \hat{\mF}_i,
\end{equation*}
which recovers the standard exponential moving average form of the Fisher estimate.

\noindent We now consider the parameter update step in Equation~(\ref{eq:update_parameter}). Substituting the Kalman gain from Equation~(\ref{eq:inf_k}), together with $\mP_i = \beta_i \bar{\mF}_i^{-1}$, yields
\begin{equation*}
    \vtheta_i = \vtheta_{i-1} + \beta_i \bar \mF_i^{-1} \mH_i^\top \mR_i^{-1} \rve_i .
\end{equation*}
Under the \kpgcolor{KPG} formulation, substituting $\mH_i$, $\rve_i$, and $\mR_i = \frac{1}{N}\mI_N$ into the term $\mH_i^\top \mR_i^{-1} \rve_i$ gives
\begin{equation}
\label{eq:hre_kpg}
\kpgcolor{
    \mH_i^\top \mR_i^{-1} \rve_i = \frac{\kappa_i}{N(1-\gamma)} \sum_{j=1}^{N} \nabla_\theta \log \pi_{i,j}\hat{A}_{i,j} = \kappa_i \hat{\mathbf{g}}_i 
}.
\end{equation}
Setting $\kappa_i = \eta_i / \beta_i$, the \kpgcolor{KPG} parameter update reduces to
\begin{equation*}
    \vtheta_i = \vtheta_{i-1} + \eta_i \cdot \bar{\mF}_i^{-1} \hat{\vg}_i,
\end{equation*}
which exactly recovers the parameter update rule of the Online NPG algorithm.

\subsection{\koalacolor{KOALA} -- NPG Non-Equivalence}
\label{subsec:analytical-toy}

Following the same derivation as for KPG, we substitute the KOALA
observation matrix and innovation from
Equations (\ref{eq:koala_observation}) and
(\ref{eq:koala_innovation}) into the information-form Kalman filter
updates in Equations (\ref{eq:inf_k})--(\ref{eq:inf_p}).
This yields
\begin{subequations}
\begin{align}
\label{eq:hrh_koala}
\koalacolor{\mH_i^\top \mR_i^{-1}\mH_i}
&\koalacolor{=
\frac{1}{R_i}
\nabla_\theta \hat{\gL}_i
\bigl(\nabla_\theta \hat{\gL}_i\bigr)^\top
=
\frac{1}{R_i}
\hat{\vg}_i\hat{\vg}_i^\top},\\
\label{eq:hre_koala}
\koalacolor{\mH_i^\top \mR_i^{-1}\rve_i}
&\koalacolor{=
\frac{\epsilon_i}{R_i}\hat{\vg}_i},
\end{align}
\end{subequations}
where $\hat{\vg}_i$ denotes the empirical policy gradient in
Equation~(\ref{eq:empirical_g}).
Substituting Equation~(\ref{eq:hrh_koala}) into the precision update
(Equation~(\ref{eq:inf_p})) shows that KOALA recursively estimates
\[
\bar{\mG}_i
=
(1-\beta_i)\bar{\mG}_{i-1}
+
\beta_i\hat{\vg}_i\hat{\vg}_i^\top,
\]
which is an exponential moving average of the outer product of policy gradients
(OPG) matrix.

\noindent The key distinction between KOALA and KPG is the quantity that the covariance matrix tracks. 
In KOALA, covariance matrix tracks $\koalacolor{\mH_i^\top \mR_i^{-1}\mH_i
=
\frac{1}{R_i}\hat{\vg}_i\hat{\vg}_i^\top}$, where $\hat{\vg}_i\hat{\vg}_i^\top$ is weighted by products of advantages $\hat A_{i,j} \hat A_{i,k}$. In contrast, KPG's covariance tracks $\kpgcolor{\mH_i^\top \mR_i^{-1}\mH_i=\hat{\mF}_i}$, where $\hat{\mF}_i$ depends only on the score function. The OPG estimate is therefore reward-dependent, while the Fisher information is a property of the policy alone.
Moreover, in KPG, the empirical Fisher information matrix, $\hat{\mF}_i$, is obtained by summing the $N$ per-sample score outer products. Consequently, the Fisher
estimate is generally of rank up to $N$.
In contrast, KOALA first aggregates the entire mini-batch into the
single empirical policy gradient $\hat{\vg}_i$ and only then forms the
outer product, $\hat{\vg}_i\hat{\vg}_i^\top$. 
This matrix is always rank one, regardless of the mini-batch size.
The two matrices are equal only in a special, trivial situation where every per-sample
score vector $\nabla_\theta \log \pi_{i,j}$ is collinear. Otherwise, $\hat{\vg}_i\hat{\vg}_i^\top
\neq \hat{\mF}_i$, both in rank and in eigenspectrum. 
Therefore, the discrepancy is structural rather than merely a scaling issue.


%

\noindent As a result, following the same steps that produced the KPG update, the KOALA parameter update reduces to
\[
\vtheta_i
=
\vtheta_{i-1}
+
\eta_i \cdot
\bar{\mG}_i^{-1}
\hat{\vg}_i,
\]
where the preconditioner is the inverse OPG estimate rather than the inverse Fisher estimate used by the online natural policy gradient.
Because KOALA accumulates rank-one, batch-collapsed outer products instead of empirical Fisher matrices, no choice of learning rate $\eta_i$ can
recover the online natural policy gradient update. This establishes
that, unlike KPG, KOALA is not equivalent to online NPG.

\section{Convergence Analysis}
\label{sec:convergence}


In this section, we rigorously analyze and compare the sample complexity for global convergence of \koalacolor{KOALA} and \kpgcolor{KPG}. 
We show that, by exactly recovering the natural policy gradient update, KPG attains the $\gO(\varepsilon^{-3})$ rate of standard NPG, whereas for KOALA we obtain the weaker $\gO(\varepsilon^{-4})$ upper bound that \citet{liu2020improved} prove for vanilla policy gradient. 

\subsection{Assumptions and Lemmas}
\label{subsec:assumptions}

To establish global convergence, we follow the standard framework of \citet{liu2020improved}. 
Specifically, we assume (S1) bounded rewards, (S2) a score bounded by $G_{\max}$ and $M$-Lipschitz, which makes $J$ $L$-smooth, and (S3) an $L_F$-Lipschitz Fisher matrix with $\mF_\rho\succeq\mu_F\mI_n$ (Supp. Assumptions~\ref{assump:bounded-reward}--\ref{assump:matrix-regularity}), and a sampling condition (Supp. Assumption~\ref{assump:sampling}): given the past, the $N$ samples of a batch are i.i.d.\ draws from $d^{\pi_\theta}_\rho\pi_\theta$ with unbiased, bounded advantage estimates.
%
In addition to these generic assumptions, we use the following assumption and lemmas specifically for the \koalacolor{KOALA} and \kpgcolor{KPG} analysis. Formal proofs of the lemmas appear in the supplementary materials.


\begin{assumption}[Bounded Posterior Covariance]\label{assump:posterior-covariance}

Let the fading factor $\lambda$ and, for KOALA, the observation variance $R$ be constant, and define the normalized covariance $\tilde{\mP}_i=\mP_i/\lambda$ for \kpgcolor{KPG} and $\tilde{\mP}_i=\mP_i/(\lambda R)$ for \koalacolor{KOALA}. There exist constants $0 < \alpha \le \beta$ such that for all $i \ge 0$, $\alpha \mI_n \preceq \tilde{\mP}_i \preceq \beta \mI_n$.

\end{assumption}
%

\noindent The lower bound follows from the bounded score (Supp. Lemma~\ref{lem:cov-lower}). The upper bound asks that KPG's running Fisher estimate $\tilde{\mP}_i^{-1}=\bar{\mF}_i$ stay non-degenerate, the counterpart of $\mF_\rho\succeq\mu_F\mI_n$ in the NPG analysis of \citet{liu2020improved}. Fading memory with $\mQ=\mathbf{0}$ does not guarantee it, so we assume it; damping each batch Fisher by $\delta\mI_n$ would give $\beta=\max\{\|\tilde{\mP}_0\|,1/\delta\}$. For KOALA, $\beta$ must also be uniform across accuracy-dependent step sizes (Supp. Assumption~\ref{assump:koala-uniform}).


\begin{lemma}[Mini-Batch Estimator Variance Bound]\label{lem:minibatch-variance}

Under S1, S2 and the sampling condition, the mini-batch gradient and Fisher estimators satisfy $\E_{i-1}[\|\hat{\vg}_i - \nabla J(\vtheta_{i-1})\|^2] \leq \frac{\sigma_{PG}^2}{N}$ and $\E_{i-1}[\|\hat{\mF}_i - \mF_\rho(\vtheta_{i-1})\|_F^2] \leq \frac{\sigma_F^2}{N}$.

\end{lemma}
%
\noindent This standard bound shows that the noise in both estimators shrinks at rate $1/N$, which underlies the estimation-variance terms in Lemmas \ref{lem:unified-tracking} and \ref{lem:stationary-convergence}.

\begin{lemma}[Preconditioner Tracking Error Bound]\label{lem:unified-tracking}

Suppose S1--S3 and the sampling condition hold, and $\lambda_i=\lambda$. For \kpgcolor{KPG}, the normalized precision $\tilde{\mP}_i^{-1}=\lambda\mP_i^{-1}=\bar{\mF}_i$ tracks the Fisher matrix $\mM=\mF_\rho$, with $L_M=L_F$ and $\sigma_M^2=\sigma_F^2$. With $\vtheta_i=\vtheta_{i-1}+\bar{\eta}\vw^i$, its time-averaged tracking error satisfies:

\begin{align*}
\frac{1}{\gI} \sum_{i=1}^{\gI} \E \! \left[\|\tilde{\mP}_i^{-1} - \mM(\vtheta_{i-1})\|_F^2 \! \right] \!
\leq \! \frac{2 \E\left[\|\tilde{\mP}_0^{-1} \! - \! \mM(\vtheta_0)\|_F^2\right]}{\gI \lambda} \\
+ \frac{4 L_M^2 \bar{\eta}^2}{\lambda^2} \left( \frac{1}{\gI} \sum_{i=1}^{\gI} \E\left[\|\vw^i\|^2\right] \right) + \frac{2 \lambda \sigma_M^2}{N}.&
\end{align*}
\end{lemma}
%
%

\noindent This bound controls the lag of KPG's preconditioner, which the NPG analysis of \citet{liu2020improved} does not have, since it uses a fresh Fisher estimate at the current policy; it enters the direction-mismatch term of the optimality gap.

\paragraph{KOALA's population target.}
By contrast, KOALA's analysis does not use preconditioner tracking. At a fixed policy with i.i.d.\ samples, the expected rank-one increment averaged by KOALA's normalized precision is
\begin{equation*}
\mM_N = \E\big[\hat{\vg}_i\hat{\vg}_i^\top\big] = \nabla J\,\nabla J^\top + \frac{1}{N}\bm{\Sigma},
\end{equation*}
where $\bm{\Sigma}$ is the covariance of one sample's gradient term $(1-\gamma)^{-1}\nabla_\theta\log\pi_{i,j}\hat A_{i,j}$. The matrix $\mM_N$ is positive definite if and only if no nonzero direction orthogonal to $\nabla J$ lies in the kernel of $\bm{\Sigma}$. Moreover, for any unit vector $\vv\perp\nabla J$, we have $\vv^\top\mM_N\vv = \vv^\top\bm{\Sigma}\vv / N$; hence, whenever $n\ge 2$, the smallest eigenvalue of $\mM_N$ is at most $\|\bm{\Sigma}\|_2 / N$, and $\|\mM_N^{-1}\|_2$ cannot be bounded uniformly as $N$ grows. A tracking-based argument that grows the batch size $N$ (as in Lemma~\ref{lem:unified-tracking} for KPG) therefore cannot be applied to KOALA; instead, our analysis of KOALA keeps $N$ fixed and never inverts $\mM_N$.


\begin{lemma}[Stationary Convergence of \koalacolor{KOALA} and \kpgcolor{KPG}]\label{lem:stationary-convergence}

Suppose S1, S2, Assumption~\ref{assump:posterior-covariance} and the sampling condition hold, and write the iterates of Algorithm~\ref{alg:kpg-koala} as $\vtheta_i=\vtheta_{i-1}+\bar{\eta}\,\tilde{\mP}_i\hat{\vg}_i$ with a constant effective step size $\bar{\eta}\le\alpha/(4L\beta^2)$ ($\bar{\eta}=\kappa\lambda$ for KPG, $\bar{\eta}=\lambda\epsilon$ for KOALA). Then, with $\Delta_J=J(\pi^\star)-J(\vtheta_0)$,
\begin{equation*}
\frac{1}{\gI} \sum_{i=1}^{\gI} \E\left[\|\nabla J(\vtheta_{i-1})\|^2\right] \le \frac{4\Delta_J}{\alpha\bar{\eta}\gI}+\frac{3\beta\sigma_{PG}^2}{\alpha N}.
\end{equation*}
In particular, for KPG, $\gI=\gO(\varepsilon^{-1})$ and $N=\gO(\varepsilon^{-1})$ make the average $\gO(\varepsilon)$.

\end{lemma}

\noindent The bound holds pathwise, so the dependence of $\tilde{\mP}_i$ on the current batch needs no independence argument (proof in the supplementary material). Lemma~\ref{lem:stationary-convergence} only bounds the average squared gradient that enters the update-norm and mismatch terms of Theorem~\ref{thm:unified_convergence}; KOALA's analysis keeps $N$ fixed and uses its own bound.



\subsection{Global Convergence}
\label{subsec:global-convergence}
%
%
%
We adopt the global convergence framework established by \citet{liu2020improved}:

\begin{proposition}[Global Optimality Gap]\label{pro:global-gap}

Suppose S2 and the bias condition below hold. Let $\pi^\star$ be an optimal policy, and let $\{\vtheta_i\}_{i=1}^\gI$ be generated by $\vtheta_i = \vtheta_{i-1} + \bar{\eta}\,\vw^i$ with a constant step size $\bar{\eta}$ and direction $\vw^i$. Then:
%
%
\begin{equation*} \label{eq:liu-framework}
\begin{aligned}
    &J(\pi^\star) - \frac{1}{\gI} \sum_{i=1}^{\gI} \E[J(\vtheta_{i-1})] \\
    &\le \frac{\sqrt{\varepsilon_{\mathrm{bias}}}}{1-\gamma} + \frac{1}{\bar{\eta} \gI} \E_{\rvs\sim d^{\pi^\star}_\rho} \left[ D_{KL}\left( \pi^\star(\cdot|\rvs) \,||\, \pi_{\theta_0}(\cdot|\rvs) \right) \right] \\
    &\quad + \frac{M\bar{\eta}}{2 \gI} \sum_{i=1}^{\gI} \E[\|\vw^i\|^2] \\
    &\quad + \frac{G_{\max}}{\gI} \sum_{i=1}^{\gI} \E\left[ \big\|\E_{i-1}[\vw^i] - \mF_\rho^{-1}(\vtheta_{i-1})\nabla J(\vtheta_{i-1})\big\| \right].
\end{aligned}
\end{equation*}
\end{proposition}
\noindent
Here $\E_{i-1}$ is the expectation given the past, and $\varepsilon_{\mathrm{bias}}$ is the transferred compatible function approximation error of \citet{liu2020improved}: for all $\vtheta$,
\begin{equation*}
\begin{aligned}
&\E_{(\rvs,\rva)\sim\nu^\star}\Big[\big(A^{\pi_\theta}(\rvs,\rva)\\
&\quad-(1-\gamma)(\vw^\theta_\star)^\top\nabla_\theta\log\pi_\theta(\rva|\rvs)\big)^2\Big]\le\varepsilon_{\mathrm{bias}},
\end{aligned}
\end{equation*}
with $\vw^\theta_\star=\mF_\rho^{-1}(\vtheta)\nabla J(\vtheta)$ and $\nu^\star$ the state-action distribution of $\pi^\star$.



\begin{theorem}[Global Convergence of \koalacolor{KOALA} and \kpgcolor{KPG}]\label{thm:unified_convergence}
Suppose S1--S3, Assumption~\ref{assump:posterior-covariance} (with $\alpha,\beta$ independent of $\varepsilon$), the sampling condition, and the bias condition hold, and that the initial KL divergence $D_0 := \E_{\rvs\sim d^{\pi^\star}_\rho}\big[D_{\mathrm{KL}}(\pi^\star(\cdot\mid\rvs)\,\|\,\pi_{\theta_0}(\cdot\mid\rvs))\big] < \infty$. Let $\{\vtheta_i\}_{i=1}^\gI$ be generated by Algorithm~\ref{alg:kpg-koala} with batch size $N$ and iteration horizon $\gI$, written as in Proposition~\ref{pro:global-gap}. For any precision $\varepsilon \in (0,1]$:
\begin{enumerate}

\item \koalacolor{\textbf{(KOALA)}} With a fixed batch size $N$, constant $R$, $\beta$ uniform across the accuracy-indexed runs (Supp. Assumption~\ref{assump:koala-uniform}), and parameter choices $\bar{\eta} = c_1\varepsilon^{2} = \mathcal{O}(\varepsilon^{2})$, $\lambda = c_2\varepsilon = \mathcal{O}(\varepsilon)$, and $\gI = \lceil c_3\varepsilon^{-4}\rceil = \mathcal{O}(\varepsilon^{-4})$ (for positive constants $c_1, c_2, c_3$ specified in the proof), KOALA achieves:
\begin{equation*}
\begin{aligned}
J(\pi^\star) - \frac{1}{\gI}\sum_{i=1}^{\gI}\E[J(\vtheta_{i-1})] \le \frac{\sqrt{\varepsilon_{\mathrm{bias}}}}{1-\gamma} + \mathcal{O}(\kappa_{\mathrm{struct}} \cdot \varepsilon),
\end{aligned}
\end{equation*}
where $\kappa_{\mathrm{struct}} = 2\beta+1/\mu_F$, using $N\cdot\gI = \mathcal{O}(\varepsilon^{-4})$ samples.

\item \kpgcolor{\textbf{(KPG)}} With constant $\lambda \in (0,1)$ and $\bar{\eta} = \kappa\lambda \le \alpha/(4L\beta^2)$, choosing $N = \lceil c_N\varepsilon^{-2}\rceil = \mathcal{O}(\varepsilon^{-2})$ and $\gI = \lceil c_\gI\varepsilon^{-1}\rceil = \mathcal{O}(\varepsilon^{-1})$ (for any constants $c_N, c_\gI > 0$), KPG achieves:
\begin{equation*}
\begin{aligned}
J(\pi^\star) - \frac{1}{\gI}\sum_{i=1}^{\gI}\E[J(\vtheta_{i-1})] \le \frac{\sqrt{\varepsilon_{\mathrm{bias}}}}{1-\gamma} + \mathcal{O}(\varepsilon),
\end{aligned}
\end{equation*}
using $N\cdot\gI = \mathcal{O}(\varepsilon^{-3})$ samples, matching the standard sample complexity of unaccelerated NPG \citep{liu2020improved}.

\end{enumerate}
\end{theorem}
\noindent Both rates bound the $\varepsilon$-global optimality gap, under which \citet{liu2020improved} prove $\gO(\varepsilon^{-3})$ for NPG and $\gO(\varepsilon^{-4})$ for vanilla policy gradient. 

\begin{proof}
We establish the global optimality bounds for both algorithms from Proposition~\ref{pro:global-gap}. In both cases, Algorithm~\ref{alg:kpg-koala} takes the preconditioned form $\vtheta_i = \vtheta_{i-1} + \bar{\eta}\,\vw^i$ with $\vw^i = \tilde{\mP}_i\hat{\vg}_i$ ($\tilde{\mP}_i = \mP_i/\lambda$, $\bar{\eta} = \kappa\lambda$ for KPG; $\tilde{\mP}_i = \mP_i/(\lambda R)$, $\bar{\eta} = \lambda\epsilon$ for KOALA). Throughout the proof, denote the exact NPG direction by $\vw^i_\star := \mF_\rho^{-1}(\vtheta_{i-1})\nabla J(\vtheta_{i-1})$, let
\begin{equation*}
\gE := \frac{1}{\gI}\sum_{i=1}^{\gI}\E\big[\|\nabla J(\vtheta_{i-1})\|^2\big],
\end{equation*}
and abbreviate $\nabla J := \nabla J(\vtheta_{i-1})$ and $\mF_\rho := \mF_\rho(\vtheta_{i-1})$ inside iteration-$i$ inequalities. By Proposition~\ref{pro:global-gap},
\begin{equation*}
\begin{aligned}
&J(\pi^\star) - \frac{1}{\gI}\sum_{i=1}^{\gI}\E[J(\vtheta_{i-1})] \le \frac{\sqrt{\varepsilon_{\mathrm{bias}}}}{1-\gamma} + \frac{D_0}{\bar{\eta}\gI} \\
&\quad + \frac{M\bar{\eta}}{2\gI}\sum_{i=1}^{\gI}\E[\|\vw^i\|^2] \\
&\quad + \frac{G_{\max}}{\gI}\sum_{i=1}^{\gI}\E\big[\|\E_{i-1}[\vw^i] - \vw^i_\star\|\big].
\end{aligned}
\end{equation*}
Both algorithms share the same bound on the update-norm term and diverge only in how they control the direction-mismatch term: KPG tracks the Fisher matrix $\mF_\rho$ with a growing batch $N = \gO(\varepsilon^{-2})$, whereas KOALA keeps $N$ fixed (because $\mM_N^{-1}$ cannot be bounded uniformly in $N$) and drives $\gE$ to $\gO(\varepsilon^2)$ via a smaller step size $\bar{\eta}$ and fading factor $\lambda$.

\paragraph{Shared update-norm bound.}
Because $\|\tilde{\mP}_i\|_2 \le \beta$ holds pathwise (Assumption~\ref{assump:posterior-covariance}), $\E_{i-1}[\hat{\vg}_i] = \nabla J$ (unbiasedness under the sampling condition), and $\E_{i-1}[\|\hat{\vg}_i - \nabla J\|^2] \le \sigma_{PG}^2/N$ (Lemma~\ref{lem:minibatch-variance}), expanding $\hat{\vg}_i = \nabla J + (\hat{\vg}_i - \nabla J)$ gives
\begin{equation*}
\begin{aligned}
\E_{i-1}[\|\vw^i\|^2] &\le \beta^2\,\E_{i-1}[\|\hat{\vg}_i\|^2] \\
&= \beta^2\Big(\|\nabla J\|^2 + \E_{i-1}[\|\hat{\vg}_i - \nabla J\|^2]\Big) \\
&\le \beta^2\left(\|\nabla J\|^2 + \frac{\sigma_{PG}^2}{N}\right).
\end{aligned}
\end{equation*}
Taking total expectations and averaging over $i = 1, \dots, \gI$ yields
\begin{equation}\label{eq:shared-update-norm}
\frac{1}{\gI}\sum_{i=1}^{\gI}\E[\|\vw^i\|^2] \le \beta^2\left(\gE + \frac{\sigma_{PG}^2}{N}\right).
\end{equation}

\paragraph{\kpgcolor{Part I: Global Convergence of KPG.}}
Fix constant $\lambda \in (0,1)$ and $\bar{\eta} = \kappa\lambda \le \alpha/(4L\beta^2)$, and set $N = \lceil c_N\varepsilon^{-2}\rceil$ and $\gI = \lceil c_\gI\varepsilon^{-1}\rceil$ for constants $c_N, c_\gI > 0$. By Lemma~\ref{lem:stationary-convergence} and $\varepsilon \in (0,1]$,
\begin{equation*}
\begin{aligned}
\gE &\le \frac{4\Delta_J}{\alpha\bar{\eta}\gI} + \frac{3\beta\sigma_{PG}^2}{\alpha N} \\
&\le \left(\frac{4\Delta_J}{\alpha\bar{\eta}c_\gI} + \frac{3\beta\sigma_{PG}^2}{\alpha c_N}\right)\varepsilon = \gO(\varepsilon).
\end{aligned}
\end{equation*}
We now bound each of the three penalty terms in Proposition~\ref{pro:global-gap}.

\emph{1. KL divergence penalty.} Since $D_0 < \infty$ and $\bar{\eta}$ is constant,
\begin{equation*}
\frac{D_0}{\bar{\eta}\gI} \le \frac{D_0}{\bar{\eta}c_\gI}\varepsilon = \gO(\varepsilon).
\end{equation*}

\emph{2. Parameter update norm.} By Equation~(\ref{eq:shared-update-norm}), since $\gE = \gO(\varepsilon)$ and $\sigma_{PG}^2/N \le (\sigma_{PG}^2/c_N)\varepsilon^2 = \gO(\varepsilon)$,
\begin{equation*}
\frac{M\bar{\eta}}{2\gI}\sum_{i=1}^{\gI}\E[\|\vw^i\|^2] \le \frac{M\bar{\eta}\beta^2}{2}\left(\gE + \frac{\sigma_{PG}^2}{N}\right) = \gO(\varepsilon).
\end{equation*}

\emph{3. Geometric direction mismatch.} By Jensen's inequality, $\|\E_{i-1}[\vw^i] - \vw^i_\star\| \le \E_{i-1}[\|\vw^i - \vw^i_\star\|]$. Adding and subtracting $\tilde{\mP}_i\nabla J$ and applying the triangle inequality decomposes the per-step mismatch into gradient noise and preconditioner tracking error:
\begin{equation*}
\|\vw^i - \vw^i_\star\| \le \|\tilde{\mP}_i\|_2\,\|\hat{\vg}_i - \nabla J\| + \big\|(\tilde{\mP}_i - \mF_\rho^{-1})\nabla J\big\|.
\end{equation*}
For the gradient-noise part, Assumption~\ref{assump:posterior-covariance}, Jensen's inequality, and Lemma~\ref{lem:minibatch-variance} yield
\begin{equation*}
\begin{aligned}
\E\big[\|\tilde{\mP}_i\|_2\,\|\hat{\vg}_i - \nabla J\|\big] &\le \beta\sqrt{\E\big[\|\hat{\vg}_i - \nabla J\|^2\big]} \\
&\le \frac{\beta\sigma_{PG}}{\sqrt{N}} \le \frac{\beta\sigma_{PG}}{\sqrt{c_N}}\varepsilon = \gO(\varepsilon).
\end{aligned}
\end{equation*}
For the preconditioner-tracking part, applying the matrix inverse identity $\mA^{-1} - \mB^{-1} = \mA^{-1}(\mB - \mA)\mB^{-1}$ with $\mA = \tilde{\mP}_i^{-1}$ and $\mB = \mF_\rho$, together with $\|\tilde{\mP}_i\|_2 \le \beta$ (Assumption~\ref{assump:posterior-covariance}), $\|\mF_\rho^{-1}\|_2 \le 1/\mu_F$ (S3), and $\|\cdot\|_2 \le \|\cdot\|_F$, gives
\begin{equation*}
\begin{aligned}
\big\|(\tilde{\mP}_i - \mF_\rho^{-1})\nabla J\big\| &= \big\|\tilde{\mP}_i(\mF_\rho - \tilde{\mP}_i^{-1})\mF_\rho^{-1}\nabla J\big\| \\
&\le \frac{\beta}{\mu_F}\,\|\tilde{\mP}_i^{-1} - \mF_\rho\|_F\,\|\nabla J\|.
\end{aligned}
\end{equation*}
Averaging over $i = 1, \dots, \gI$ and applying the Cauchy--Schwarz inequality over both iterations and randomness yields
\begin{equation*}
\begin{aligned}
&\frac{1}{\gI}\sum_{i=1}^{\gI}\E\big[\|\tilde{\mP}_i^{-1} - \mF_\rho\|_F\,\|\nabla J\|\big] \\
&\quad \le \sqrt{\frac{1}{\gI}\sum_{i=1}^{\gI}\E\big[\|\tilde{\mP}_i^{-1} - \mF_\rho\|_F^2\big]}\cdot\sqrt{\gE}.
\end{aligned}
\end{equation*}
By Lemma~\ref{lem:unified-tracking} (with $\mM = \mF_\rho$, $L_M = L_F$, and $\sigma_M^2 = \sigma_F^2$) and Equation~(\ref{eq:shared-update-norm}), the average squared tracking error satisfies
\begin{equation*}
\begin{aligned}
&\frac{1}{\gI}\sum_{i=1}^{\gI}\E\big[\|\tilde{\mP}_i^{-1} - \mF_\rho\|_F^2\big] \le \frac{2\E\big[\|\tilde{\mP}_0^{-1} - \mF_\rho(\vtheta_0)\|_F^2\big]}{\gI\lambda} \\
&\quad + \frac{4L_F^2\bar{\eta}^2\beta^2}{\lambda^2}\left(\gE + \frac{\sigma_{PG}^2}{N}\right) + \frac{2\lambda\sigma_F^2}{N} = \gO(\varepsilon).
\end{aligned}
\end{equation*}
Since both factors inside the square roots are $\gO(\varepsilon)$, their product is $\gO(\sqrt{\varepsilon})\cdot\gO(\sqrt{\varepsilon}) = \gO(\varepsilon)$. Multiplying by $G_{\max}$, the full direction-mismatch penalty is $\gO(\varepsilon)$.

Combining all three terms in Proposition~\ref{pro:global-gap} gives $J(\pi^\star) - \frac{1}{\gI}\sum_{i=1}^{\gI}\E[J(\vtheta_{i-1})] \le \frac{\sqrt{\varepsilon_{\mathrm{bias}}}}{1-\gamma} + \gO(\varepsilon)$, where all hidden constants depend on $\alpha$ and $\beta$ (independent of $\varepsilon$). The total number of samples is $N\cdot\gI = \gO(\varepsilon^{-2})\cdot\gO(\varepsilon^{-1}) = \gO(\varepsilon^{-3})$.

\paragraph{\koalacolor{Part II: Global Convergence of KOALA.}}
Because KOALA's population target $\mM_N$ has eigenvalues of order $1/N$ orthogonal to $\nabla J$, we keep the batch size $N$ and observation variance $R$ fixed and follow the fixed-batch policy gradient strategy \citep{liu2020improved,yuan2022general}: we bound the direction mismatch by $\kappa_{\mathrm{struct}}\|\nabla J\| + \gO(\lambda)$ and drive $\gE$ to $\gO(\varepsilon^2)$. Consider runs sharing $N$, $R$, $\vtheta_0$, and normalized initial covariance $\tilde{\mP}_0 = \mC_0$ (raw $\mP_0 = \lambda R\,\mC_0$), across which $\tilde{\mP}_i \preceq \beta\mI_n$ holds with one $\varepsilon$-independent constant $\beta$ (Supp. Assumption~\ref{assump:koala-uniform}). Under S2 and the sampling condition ($|\hat{A}_{i,j}| \le A_{\max}$), the empirical gradient is uniformly bounded by $\|\hat{\vg}_i\| \le B := G_{\max}A_{\max}/(1-\gamma)$. Choose
\begin{equation*}
\bar{\eta} = c_1\varepsilon^2, \qquad \lambda = c_2\varepsilon, \qquad \gI = \lceil c_3\varepsilon^{-4}\rceil,
\end{equation*}
with $c_3 > 0$, $0 < c_1 \le \alpha/(8L\beta^2)$, and $0 < c_2 \le \min\big\{\tfrac{1}{2},\, 1/(4\beta B^2)\big\}$ (so the target loss decrement is $\epsilon = \bar{\eta}/\lambda = (c_1/c_2)\varepsilon$).

\emph{1. Decoupling $\tilde{\mP}_i$ from the current batch and bounding the mismatch.}
From Equations~(\ref{eq:inf_p}) and~(\ref{eq:hrh_koala}) with $\tilde{\mP}_i = \mP_i/(\lambda R)$, KOALA's normalized precision obeys $\tilde{\mP}_i^{-1} = (1-\lambda)\tilde{\mP}_{i-1}^{-1} + \lambda\hat{\vg}_i\hat{\vg}_i^\top$. Because $\tilde{\mP}_i$ depends on the current batch $\hat{\vg}_i$, we separate it via the predicted normalized covariance $\tilde{\mP}_{i|i-1} := \tilde{\mP}_{i-1}/(1-\lambda)$, which depends only on the past and, for $\lambda \le \tfrac{1}{2}$, satisfies $\alpha\mI_n \preceq \tilde{\mP}_{i|i-1} \preceq 2\beta\mI_n$. Since $\tilde{\mP}_i^{-1} = \tilde{\mP}_{i|i-1}^{-1} + \lambda\hat{\vg}_i\hat{\vg}_i^\top$ is a rank-one update, the Sherman--Morrison formula gives
\begin{equation*}
\tilde{\mP}_i = \tilde{\mP}_{i|i-1} - \frac{\lambda\,\tilde{\mP}_{i|i-1}\hat{\vg}_i\hat{\vg}_i^\top\tilde{\mP}_{i|i-1}}{1 + \lambda\,\hat{\vg}_i^\top\tilde{\mP}_{i|i-1}\hat{\vg}_i}.
\end{equation*}
Multiplying on the right by $\hat{\vg}_i$ simplifies the update direction to a scalar rescaling of the past-measurable preconditioned gradient:
\begin{equation*}
\vw^i = \tilde{\mP}_i\hat{\vg}_i = s_i\,\tilde{\mP}_{i|i-1}\hat{\vg}_i, \qquad s_i := \frac{1}{1 + \lambda\,\hat{\vg}_i^\top\tilde{\mP}_{i|i-1}\hat{\vg}_i}.
\end{equation*}
Since $0 \le \lambda\,\hat{\vg}_i^\top\tilde{\mP}_{i|i-1}\hat{\vg}_i \le 2\lambda\beta B^2 \le \tfrac{1}{2}$ (using $\lambda \le c_2 \le 1/(4\beta B^2)$ and $\varepsilon \le 1$), the scalar $s_i$ lies in $\big[(1+2\lambda\beta B^2)^{-1},\, 1\big] \subseteq \big[\tfrac{2}{3}, 1\big]$, an interval of length at most $2\lambda\beta B^2$. Writing $\hat{\vg}_i = \nabla J + \bm{\xi}_i$ with $\E_{i-1}[\bm{\xi}_i] = \bm{0}$ and $\E_{i-1}[\|\bm{\xi}_i\|^2] \le \sigma_{PG}^2/N$ (Lemma~\ref{lem:minibatch-variance}), and setting $\bar{s}_i := \E_{i-1}[s_i] \in [\tfrac{2}{3},1]$ and $\ve_i := \tilde{\mP}_{i|i-1}\E_{i-1}[(s_i - \bar{s}_i)\bm{\xi}_i]$, we obtain
\begin{equation}\label{eq:koala-cond-mean}
\E_{i-1}[\vw^i] = \bar{s}_i\,\tilde{\mP}_{i|i-1}\nabla J + \ve_i.
\end{equation}
Because $s_i$ lies in an interval of length at most $2\lambda\beta B^2$, its conditional standard deviation is at most half the interval length, $\sqrt{\E_{i-1}[(s_i - \bar{s}_i)^2]} \le \lambda\beta B^2$. By $\|\tilde{\mP}_{i|i-1}\|_2 \le 2\beta$ and the Cauchy--Schwarz inequality,
\begin{equation}\label{eq:koala-e-bound}
\begin{aligned}
\|\ve_i\| &\le 2\beta\,\E_{i-1}\big[|s_i - \bar{s}_i|\,\|\bm{\xi}_i\|\big] \\
&\le 2\beta\sqrt{\E_{i-1}[(s_i - \bar{s}_i)^2]}\sqrt{\E_{i-1}[\|\bm{\xi}_i\|^2]} \\
&\le \frac{2\lambda\beta^2 B^2\sigma_{PG}}{\sqrt{N}}.
\end{aligned}
\end{equation}
Thus, up to the $\gO(\lambda)$ error $\ve_i$, the conditional expected direction $\E_{i-1}[\vw^i]$ is a bounded $\mathcal{F}_{i-1}$-measurable matrix applied to $\nabla J$. Using $\|\bar{s}_i\tilde{\mP}_{i|i-1}\|_2 \le 2\beta$, $\|\mF_\rho^{-1}\|_2 \le 1/\mu_F$, and the triangle inequality gives
\begin{equation}\label{eq:koala-mismatch}
\begin{aligned}
\big\|\E_{i-1}[\vw^i] - \vw^i_\star\big\| &\le \Big(2\beta + \frac{1}{\mu_F}\Big)\|\nabla J\| + \|\ve_i\| \\
&= \kappa_{\mathrm{struct}}\|\nabla J\| + \|\ve_i\|,
\end{aligned}
\end{equation}
where $\kappa_{\mathrm{struct}} = 2\beta + 1/\mu_F$. This mirrors the vanilla policy gradient mismatch bound of \citet{liu2020improved}, with $2\beta$ in place of $1$.

\emph{2. Fixed-batch stationary convergence.}
Lemma~\ref{lem:stationary-convergence} bounds the inner product pathwise and leaves a constant noise floor $3\beta\sigma_{PG}^2/(\alpha N)$ at fixed $N$. Using Equation~(\ref{eq:koala-cond-mean}) instead removes that floor. By $L$-smoothness of $J$ (S1--S2),
\begin{equation*}
J(\vtheta_i) \ge J(\vtheta_{i-1}) + \bar{\eta}\,\nabla J^\top\vw^i - \frac{L\bar{\eta}^2}{2}\|\vw^i\|^2.
\end{equation*}
Taking $\E_{i-1}[\cdot]$, using $\bar{s}_i \ge \tfrac{2}{3}$ and $\tilde{\mP}_{i|i-1} \succeq \alpha\mI_n$, and applying Young's inequality ($\|\nabla J\|\,\|\ve_i\| \le \frac{\alpha}{4}\|\nabla J\|^2 + \frac{1}{\alpha}\|\ve_i\|^2$, noting $\tfrac{2}{3} - \tfrac{1}{4} = \tfrac{5}{12} \ge \tfrac{1}{4}$),
\begin{equation*}
\begin{aligned}
\nabla J^\top\E_{i-1}[\vw^i] &= \bar{s}_i\,\nabla J^\top\tilde{\mP}_{i|i-1}\nabla J + \nabla J^\top\ve_i \\
&\ge \frac{2\alpha}{3}\|\nabla J\|^2 - \|\nabla J\|\,\|\ve_i\| \\
&\ge \frac{\alpha}{4}\|\nabla J\|^2 - \frac{1}{\alpha}\|\ve_i\|^2.
\end{aligned}
\end{equation*}
Combining this with $\E_{i-1}[\|\vw^i\|^2] \le \beta^2(\|\nabla J\|^2 + \sigma_{PG}^2/N)$ and the step-size bound $\bar{\eta} \le c_1 \le \alpha/(8L\beta^2)$ (so $\frac{L\bar{\eta}^2\beta^2}{2} \le \frac{\alpha\bar{\eta}}{16}$ and $\frac{\alpha\bar{\eta}}{4} - \frac{\alpha\bar{\eta}}{16} = \frac{3\alpha\bar{\eta}}{16}$) yields
\begin{equation*}
\begin{aligned}
\E_{i-1}[J(\vtheta_i)] \ge{}& J(\vtheta_{i-1}) + \frac{3\alpha\bar{\eta}}{16}\|\nabla J\|^2 \\
&- \frac{\bar{\eta}}{\alpha}\|\ve_i\|^2 - \frac{L\bar{\eta}^2\beta^2\sigma_{PG}^2}{2N}.
\end{aligned}
\end{equation*}
Taking total expectations, summing over $i = 1, \dots, \gI$, using $J(\vtheta_\gI) \le J(\pi^\star)$ (so the telescoping sum is at most $\Delta_J = J(\pi^\star) - J(\vtheta_0)$), substituting Equation~(\ref{eq:koala-e-bound}), and dividing by $\frac{3\alpha\bar{\eta}\gI}{16}$ gives
\begin{equation*}
\gE \le \frac{16\Delta_J}{3\alpha\bar{\eta}\gI} + \frac{8L\beta^2\sigma_{PG}^2}{3\alpha N}\,\bar{\eta} + \frac{64\beta^4 B^4\sigma_{PG}^2}{3\alpha^2 N}\,\lambda^2.
\end{equation*}
The three terms stem respectively from the finite horizon, the fixed-batch gradient variance, and the current-batch dependence inside $\tilde{\mP}_i$.

\emph{3. Parameter scaling and final bound.}
With $\bar{\eta} = c_1\varepsilon^2$, $\lambda = c_2\varepsilon$, and $\gI = \lceil c_3\varepsilon^{-4}\rceil$ (so $\bar{\eta}\gI \ge c_1 c_3\varepsilon^{-2}$), every term above is $\gO(\varepsilon^2)$, giving $\gE \le C_1\varepsilon^2$ with
\begin{equation*}
C_1 := \frac{16\Delta_J}{3\alpha c_1 c_3} + \frac{8L\beta^2\sigma_{PG}^2 c_1}{3\alpha N} + \frac{64\beta^4 B^4\sigma_{PG}^2 c_2^2}{3\alpha^2 N}.
\end{equation*}
We now substitute into the three penalty terms of Proposition~\ref{pro:global-gap}:
\begin{itemize}
\item \emph{KL penalty:} $\frac{D_0}{\bar{\eta}\gI} \le \frac{D_0}{c_1 c_3}\varepsilon^2$.
\item \emph{Update-norm penalty:} By Equation~(\ref{eq:shared-update-norm}) and $\varepsilon \le 1$,
\begin{equation*}
\frac{M\bar{\eta}}{2\gI}\sum_{i=1}^{\gI}\E[\|\vw^i\|^2] \le \frac{Mc_1\beta^2}{2}\left(C_1 + \frac{\sigma_{PG}^2}{N}\right)\varepsilon^2.
\end{equation*}
\item \emph{Direction-mismatch penalty:} By Equations~(\ref{eq:koala-e-bound})--(\ref{eq:koala-mismatch}) and Jensen's inequality ($\frac{1}{\gI}\sum_{i=1}^{\gI}\E[\|\nabla J\|] \le \sqrt{\gE} \le \sqrt{C_1}\,\varepsilon$),
\begin{equation*}
\begin{aligned}
&\frac{G_{\max}}{\gI}\sum_{i=1}^{\gI}\E\big[\|\E_{i-1}[\vw^i] - \vw^i_\star\|\big] \\
&\quad \le G_{\max}\left(\kappa_{\mathrm{struct}}\sqrt{C_1} + \frac{2c_2\beta^2 B^2\sigma_{PG}}{\sqrt{N}}\right)\varepsilon.
\end{aligned}
\end{equation*}
\end{itemize}
Summing these three bounds and using $\varepsilon^2 \le \varepsilon$ for $\varepsilon \in (0,1]$ yields
\begin{equation*}
J(\pi^\star) - \frac{1}{\gI}\sum_{i=1}^{\gI}\E[J(\vtheta_{i-1})] \le \frac{\sqrt{\varepsilon_{\mathrm{bias}}}}{1-\gamma} + C_2\varepsilon,
\end{equation*}
where
\begin{equation*}
\begin{aligned}
C_2 &:= G_{\max}\kappa_{\mathrm{struct}}\sqrt{C_1} + \frac{2G_{\max}c_2\beta^2 B^2\sigma_{PG}}{\sqrt{N}} \\
&\quad + \frac{Mc_1\beta^2}{2}\left(C_1 + \frac{\sigma_{PG}^2}{N}\right) + \frac{D_0}{c_1 c_3}.
\end{aligned}
\end{equation*}
Because $\beta$ is uniform across the accuracy-indexed runs (Supp. Assumption~\ref{assump:koala-uniform}), both $C_1$ and $C_2$ are constants independent of $\varepsilon$. Since $\kappa_{\mathrm{struct}} = 2\beta + 1/\mu_F > 0$ is constant, the residual is $\gO(\kappa_{\mathrm{struct}}\cdot\varepsilon)$, and the total sample complexity is $N\cdot\gI = N\lceil c_3\varepsilon^{-4}\rceil = \gO(\varepsilon^{-4})$.
\end{proof}

\begin{figure}[t]
\centerline{\includegraphics[width=1.05\columnwidth]{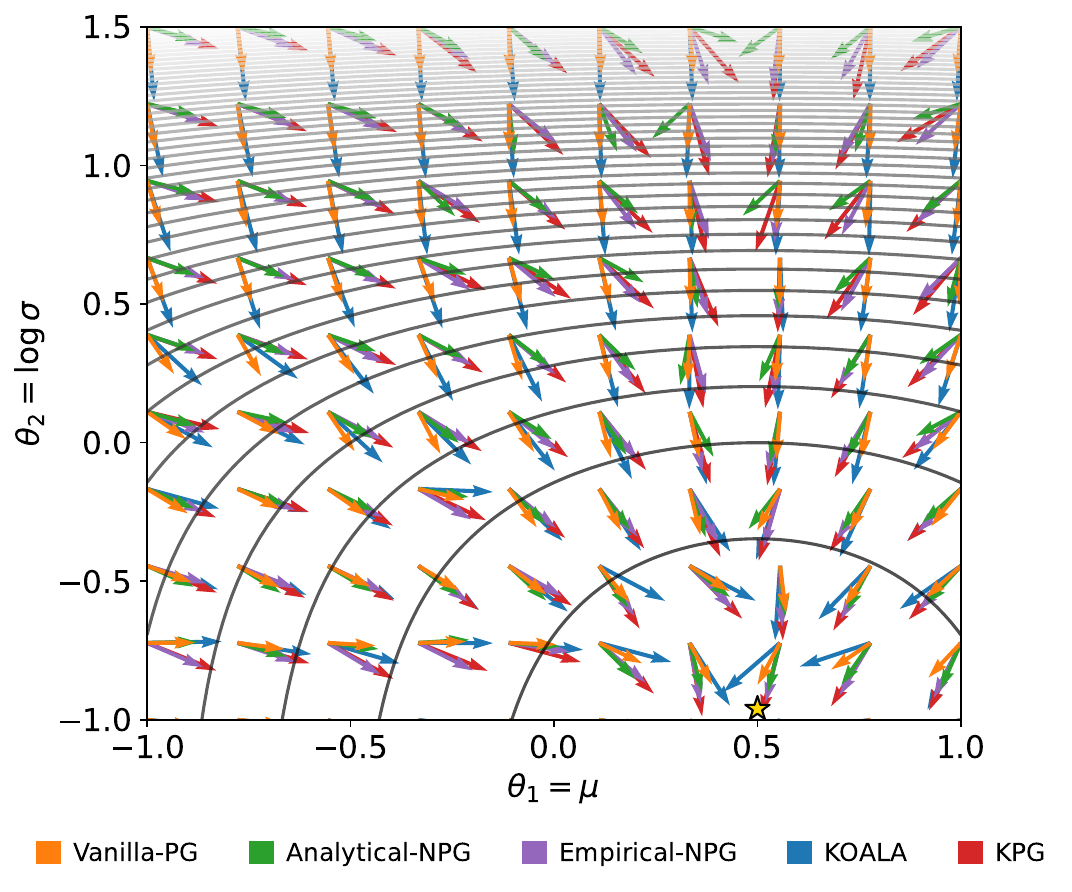}}
\caption{Visualization of Policy Optimization Directions.}
\label{fig:toy}
\end{figure}

\begin{figure*}[t]
\centerline{\includegraphics[width=\textwidth]{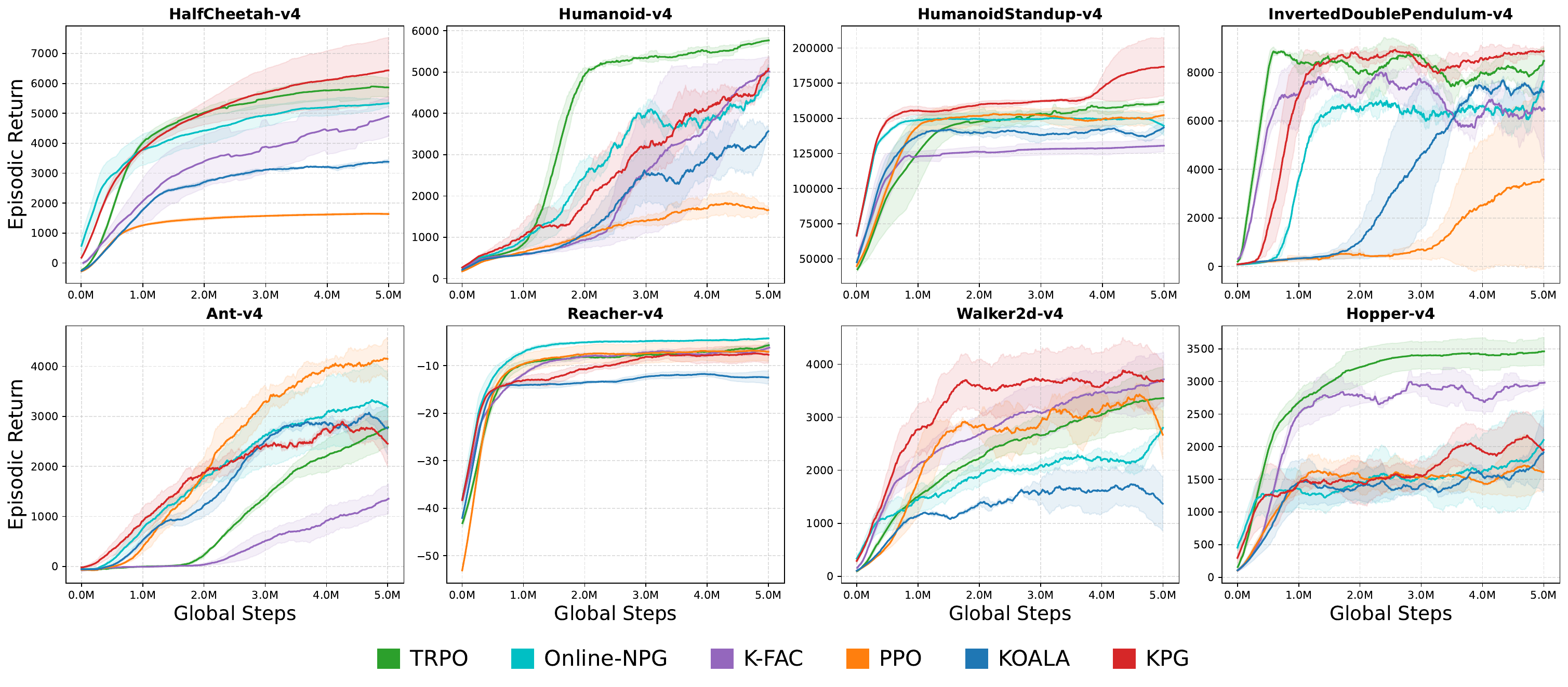}}
\caption{Episodic returns on MuJoCo continuous control benchmarks for TRPO, Online-NPG, K-FAC, PPO, KOALA, and KPG.}
\label{fig:mujoco}
\end{figure*}

\section{Empirical Comparison}
\label{sec:experiments}

In this section, we present an empirical comparison of the two algorithms. To build intuition for their respective behaviors, we first consider a low-dimensional toy setting: a single-step bandit task with a Gaussian policy, $\pi(\ra) = \gN(\ra \mid \mu, \sigma)$, parameterized by $\theta_1 = \mu$ and $\theta_2 = \log\sigma$. In this setting, the natural policy gradient admits a closed-form solution, which allows us to visualize and directly compare update directions across methods. We compare five algorithms---Vanilla-PG, Analytical-NPG, Empirical-NPG, KOALA, and KPG---where the Kalman-based update directions are obtained after a 5-step warm-up via $\mK_i \rve_i$, with hyperparameters $\gamma = 0.99$, $\kappa = 1.0$, $\lambda = 5\times10^{-5}$, and $\mQ = \mathbf{0}$. Figure \ref{fig:toy} shows the resulting parameter-update directions for these five algorithms, with the gold star marking the optimum; arrow lengths are scaled for visual clarity and do not reflect actual step sizes. Across the entire grid, KPG achieves a mean cosine similarity of 0.972 ± 0.073 with Analytical-NPG, compared with 0.819 ± 0.205 for KOALA. This indicates that KPG more closely aligns with the Analytical-NPG directions and exhibits more consistent alignment across the grid.


We further evaluate KOALA and KPG on eight continuous-control MuJoCo tasks \citep{todorov2012mujoco}, a widely adopted benchmark for policy optimization algorithms. We further compare them against three baseline methods: \textbf{TRPO} \citep{schulman2015trust}, \textbf{PPO} \citep{schulman2017proximal}, \textbf{Online-NPG} \citep{kakade2001natural}, and \textbf{K-FAC} \citep{martens2015optimizing, wu2017scalable}. TRPO and Online-NPG serve as near-exact natural policy gradient references, PPO represents a widely adopted first-order policy optimization method, and K-FAC provides an approximate natural policy gradient update. Across all experiments, we adopt an identical MLP architecture for both the policy and value networks, each consisting of two hidden layers with $64$ units and \texttt{tanh} activations. 
The empirical advantage is estimated using Generalized Advantage Estimation (GAE) method \citep{schulman2015high} with a mixing parameter $\lambda_{\mathrm{GAE}} = 0.95$, and a discount factor of $\gamma = 0.99$.
Full hyperparameter settings are provided in the Supplementary material, Table 2. Every method is trained for $5\mathrm{M}$ environment steps on each task, with results averaged over $5$ random seeds; all experiments are run on NVIDIA A100 GPUs.

We use mean episodic return to measure policy performance. As shown in the empirical results in Figure~\ref{fig:mujoco}, KPG—unlike KOALA—consistently delivers competitive and, in many cases, superior performance relative to established policy optimization baselines across the MuJoCo continuous control benchmarks. In particular, KPG outperforms KOALA on all benchmarks with the exception of \texttt{Ant} (\kpgcolor{$2724.78 \pm 206.36$} vs. \koalacolor{$2885.72 \pm 153.25$}). Moreover, KPG achieves the highest mean episodic return among all baselines and KOALA on four of the eight environments: \texttt{HalfCheetah} (\kpgcolor{$6267.87 \pm 1049.53$} vs. \koalacolor{$3285.39 \pm 55.57$}), \texttt{Walker2d} (\kpgcolor{$3745.68 \pm 571.39$} vs. \koalacolor{$1619.77 \pm 416.27$}), \texttt{HumanoidStandup} (\kpgcolor{$181917.23 \pm 18367.35$} vs. \koalacolor{$140046.18 \pm 2835.40$}), and \texttt{InvertedDoublePendulum} (\kpgcolor{$8740.71 \pm 306.92$} vs. \koalacolor{$7320.64 \pm 155.78$}).
In addition, the learning curves in Figure~\ref{fig:mujoco} indicate that KPG converges substantially faster than KOALA during the early stages of training across the majority of benchmarks. This suggests that KPG more effectively exploits local curvature information and yields update directions that better align with the geometry of the policy manifold compared to those obtained by KOALA.

\section{Conclusion}
\label{sec:conclusion}

In this work, we study two Kalman filter--based formulations for policy optimization: \koalacolor{KOALA} and \kpgcolor{KPG}. Our analysis consists of three parts: theoretical characterization, convergence and sample complexity analysis, and empirical evaluation. We show that while both algorithms share a common Kalman filter-based structure, only the new KPG framework recovers the natural policy gradient update. We further establish, through formal analysis, that KOALA exhibits sample complexity an order of magnitude higher than that of KPG. Empirically, we demonstrate that an appropriately configured Kalman-based setting, aligned with KPG, substantially improves policy optimization performance. This holds relative to established baselines, including TRPO, PPO, Online-NPG, and K-FAC. Prior work on Kalman filter as a second-order optimizer has primarily focused on supervised learning or value-function estimation in reinforcement learning. In contrast, this study establishes a foundational basis for future research on Kalman-based policy optimization.




\bibliography{reference}


\bigskip
\newpage

\section{Standard Regularity Assumptions}
\label{sec:supp-assumptions}

To establish the convergence properties of \koalacolor{KOALA} and \kpgcolor{KPG}, we rely on standard regularity conditions widely adopted in the theoretical analysis of policy gradient and natural policy gradient methods. We formalize the exact conditions here. 

\begin{assumption}[Bounded Reward]\label{assump:bounded-reward}
The reward function is uniformly bounded. There exists a constant $R_{\max} > 0$ such that for all state-action pairs $(\rvs, \rva) \in \gS \times \gA$, we have $|r(\rvs, \rva)| \le R_{\max}$.
\end{assumption}
As a direct consequence, the action-value function $Q^{\pi_\theta}(\rvs, \rva)$ and the advantage function $A^{\pi_\theta}(\rvs, \rva)$ are also strictly bounded by $\frac{R_{\max}}{1-\gamma}$ and $\frac{2R_{\max}}{1-\gamma}$, respectively.

\begin{assumption}[Bounded and Lipschitz Score Function]\label{assump:score-regularity}
The parameterized policy $\pi_\theta$ is twice differentiable with respect to $\vtheta$. The score function is uniformly bounded and Lipschitz continuous. 
%
There exist constants $G_{\max} > 0$ and $M > 0$ such that for all $\vtheta_1, \vtheta_2 \in \sR^n$ and all $(\rvs, \rva)$:
\begin{subequations}
\begin{align}
    \|\nabla_\theta \log \pi_\theta(\rva \mid \rvs)\| &\le G_{\max}, \\
    \|\nabla_\theta \log \pi_{\theta_1} - \nabla_\theta \log \pi_{\theta_2}\| &\le M \|\vtheta_1 - \vtheta_2\|.
\end{align}
\end{subequations}
\end{assumption}

Based on Assumptions \ref{assump:bounded-reward} and \ref{assump:score-regularity}, it is a standard result that the true policy objective $J(\vtheta)$ is smooth (i.e., its gradient is Lipschitz continuous). Thus, there exists a constant $L > 0$ such that for all $\vtheta_1, \vtheta_2$:
\begin{equation}\label{eq:objective-smoothness}
    |J(\vtheta_2) - J(\vtheta_1) - \langle \nabla J(\vtheta_1), \vtheta_2 - \vtheta_1 \rangle| \le \frac{L}{2}\|\vtheta_2 - \vtheta_1\|^2.
\end{equation}

\begin{assumption}[Positive-Definite and Lipschitz-Continuous Fisher Matrix]\label{assump:matrix-regularity}
For all $\vtheta$, the Fisher information matrix satisfies $\mF_\rho(\vtheta)\succeq\mu_F\mI_n$ for a constant $\mu_F > 0$, and $\mF_\rho$ is $L_F$-Lipschitz continuous in the Frobenius norm.
\end{assumption}



\begin{assumption}[Sampling Condition]\label{assump:sampling}
Given the history up to iteration $i-1$, the $N$ state-action pairs of batch $i$ are i.i.d.\ draws from $d^{\pi_{\theta_{i-1}}}_\rho\pi_{\theta_{i-1}}$, and the advantage estimates are unbiased, $\E[\hat A_{i,j}\mid\rvs_{i,j},\rva_{i,j}]=A^{\pi_{\theta_{i-1}}}(\rvs_{i,j},\rva_{i,j})$, and bounded, $|\hat A_{i,j}|\le A_{\max}$.
\end{assumption}
Advantage noise enters the variance $\sigma_{PG}^2$ of Lemma~\ref{lem:minibatch-variance-supp}. Correlated rollouts and biased advantage estimators such as GAE are not covered. Under Assumptions~\ref{assump:score-regularity} and \ref{assump:sampling}, $\|\hat{\vg}_i\|\le B:=G_{\max}A_{\max}/(1-\gamma)$.

\paragraph{Normalized covariance.} With a constant fading factor $\lambda$ and, for KOALA, a constant observation variance $R$, define $\tilde{\mP}_i=\mP_i/\lambda$ for \kpgcolor{KPG} and $\tilde{\mP}_i=\mP_i/(\lambda R)$ for \koalacolor{KOALA}. The information form of the Kalman update, $\mP_i^{-1}=(1-\lambda)\mP_{i-1}^{-1}+\mH_i^\top\mR_i^{-1}\mH_i$ (proof of Lemma~\ref{lem:effective_directions_supp}), with $\mH_i^\top\mR_i^{-1}\mH_i=\hat{\mF}_i$ for KPG and $\hat{\vg}_i\hat{\vg}_i^\top/R$ for KOALA (main paper, Theoretical Analysis), gives
\begin{equation}\label{eq:normalized-precision}
\tilde{\mP}_i^{-1}=(1-\lambda)\,\tilde{\mP}_{i-1}^{-1}+\lambda\,\hat{\mS}_i,\qquad
\hat{\mS}_i=\begin{cases}\hat{\mF}_i & \text{(KPG)},\\ \hat{\vg}_i\hat{\vg}_i^\top & \text{(KOALA)},\end{cases}
\end{equation}
so $\tilde{\mP}_i^{-1}=(1-\lambda)^i\tilde{\mP}_0^{-1}+\lambda\sum_{k=1}^{i}(1-\lambda)^{i-k}\hat{\mS}_k$ is a weighted average of the initial matrix and the past increments, with non-negative weights that sum to one. For KPG, $\tilde{\mP}_i^{-1}=\bar{\mF}_i$ is the running Fisher estimate of online NPG.

\begin{assumption}[Bounded Normalized Covariance; Assumption 1 of the main paper]\label{assump:posterior-covariance-supp}
There exist constants $0 < \alpha \le \beta$ such that for all $i \ge 0$, $\alpha \mI_n \preceq \tilde{\mP}_i \preceq \beta \mI_n$.
\end{assumption}

\begin{lemma}[The Lower Bound Holds Automatically]\label{lem:cov-lower}
Under Assumptions~\ref{assump:score-regularity} and \ref{assump:sampling}, $\tilde{\mP}_i\succeq\alpha\mI_n$ for all $i\ge0$, with $\alpha=1/\max\{\lambda_{\max}(\tilde{\mP}_0^{-1}),G_{\max}^2\}$ for KPG and $\alpha=1/\max\{\lambda_{\max}(\tilde{\mP}_0^{-1}),B^2\}$ for KOALA.
\end{lemma}
\begin{proof}
Each $\hat{\mF}_k$ is an average of outer products of scores, so $\hat{\mF}_k\preceq G_{\max}^2\mI_n$, and $\hat{\vg}_k\hat{\vg}_k^\top\preceq B^2\mI_n$. A weighted average with weights summing to one is bounded by its largest term, so $\tilde{\mP}_i^{-1}\preceq\alpha^{-1}\mI_n$; inverting gives the claim.
\end{proof}
The upper bound asks that the running average stay away from singularity. For KPG, Assumption~\ref{assump:matrix-regularity} bounds it in expectation, $\E[\tilde{\mP}_i^{-1}]\succeq\min\{\lambda_{\min}(\tilde{\mP}_0^{-1}),\mu_F\}\mI_n$, because each $\hat{\mF}_k$ has conditional mean $\mF_\rho(\vtheta_{k-1})\succeq\mu_F\mI_n$. It does not bound the realized matrix along a sample path, where the precision in a direction decays like $(1-\lambda)^i$ over a stretch of batches that do not excite that direction. Fading memory with $\mQ=\mathbf{0}$ therefore does not ensure the upper bound; we assume it, as \citet{liu2020improved} assume $\mF_\rho\succeq\mu_F\mI_n$ for NPG, and it is not verified for our experimental settings. Damping each increment, $\hat{\mS}_k+\delta\mI_n$ with $\delta>0$, would ensure it: every term of the average is then at least $\min\{\lambda_{\min}(\tilde{\mP}_0^{-1}),\delta\}\mI_n$, so $\beta=\max\{\|\tilde{\mP}_0\|,1/\delta\}$. Damping changes the algorithm, so it is not used in our experiments.

\section{Proofs of Lemmas}
\label{sec:supp-lemmas}

\begin{lemma}[Effective Update Directions]\label{lem:effective_directions_supp}
Let the general parameter update from Algorithm 1 be denoted as $\vtheta_i = \vtheta_{i-1} + \vw^i$. The effective update directions constructed by the Kalman filter for the respective branches are:
\begin{equation*}
\begin{aligned}
\koalacolor{\vw^i_{\mathrm{KOALA}}} &\koalacolor{= a_i \mP_i \hat{\vg}_i}, \\
\kpgcolor{\vw^i_{\mathrm{KPG}}} &\kpgcolor{= \kappa_i \mP_i \hat{\vg}_i},
\end{aligned}
\end{equation*}
where $\hat{\vg}_i$ is the empirical policy gradient and $a_i = \epsilon_i/R_i$, with $\epsilon_i>0$ KOALA's target loss decrement, so that the innovation is $\hat{\mathcal{L}}_i^{target} - \hat{\mathcal{L}}_i=-\epsilon_i$.

\end{lemma}

\begin{proof}
Recall the standard Kalman filter update steps for the parameter vector $\vtheta$ and the posterior covariance matrix $\mP_i$:
\begin{subequations}
\begin{align}
    \mK_i &= \mP_{i|i-1}\mH_i^\top\left(\mH_i \mP_{i|i-1}\mH_i^\top + \mR_i\right)^{-1} \label{eq:supp_kalman_gain} \\
    \mP_i &= (\mI - \mK_i \mH_i) \mP_{i|i-1} \label{eq:supp_posterior} \\
    \vw^i &= \vtheta_i - \vtheta_{i-1} = \mK_i \rve_i. \label{eq:supp_update}
\end{align}
\end{subequations}
Using the Woodbury matrix identity, the posterior covariance matrix formulation in Equation \ref{eq:supp_posterior} can be equivalently rewritten in the precision matrix (inverse covariance) form:
\begin{equation*}
    \mP_i^{-1} = \mP_{i|i-1}^{-1} + \mH_i^\top \mR_i^{-1} \mH_i.
\end{equation*}
Substituting this relation into the Kalman gain computation in Equation \ref{eq:supp_kalman_gain} yields the well-known alternative form for the Kalman gain:
\begin{equation}\label{eq:supp_gain_alternative}
    \mK_i = \mP_i \mH_i^\top \mR_i^{-1}.
\end{equation}

\paragraph{\koalacolor{Case 1: KOALA}}

For KOALA, the observation $\mH_i \in \sR^{1 \times n}$ is the row vector $\mH_i = \nabla_\theta\hat{\mathcal{L}}_i^\top=-\hat{\vg}_i^\top$, the gradient of the surrogate loss. The measurement noise $\mR_i$ is a scalar $R_i$, and the innovation is $\rve_i = \hat{\mathcal{L}}_i^{target} - \hat{\mathcal{L}}_i = -\epsilon_i$. 
Substituting these into the alternative Kalman gain expression (Equation \ref{eq:supp_gain_alternative}):
\begin{equation*}
\begin{aligned}
    \vw^i_{\mathrm{KOALA}} &= \mK_i \rve_i = \mP_i(-\hat{\vg}_i)R_i^{-1}(-\epsilon_i)\\
    &= \frac{\epsilon_i}{R_i} \mP_i \hat{\vg}_i = a_i \mP_i \hat{\vg}_i.
\end{aligned}
\end{equation*}


\paragraph{\kpgcolor{Case 2: KPG}}
For KPG, the observation $\mH_i \in \sR^{N \times n}$ is a matrix where the $j$-th row is $\frac{1}{N} \nabla_\theta \log \pi_{i,j}^\top$. The measurement noise is isotropic $\mR_i = \frac{1}{N} \mI_N \in \sR^{N \times N}$. The innovation is the vector $\rve_i \in \sR^N$, where the $j$-th component is $\frac{\kappa_i}{N(1-\gamma)} \hat{A}_{i,j}$.
Evaluating the product $\mH_i^\top \mR_i^{-1} \rve_i$:
\begin{equation*}
\begin{aligned}
    \mH_i^\top \mR_i^{-1} \rve_i &= \sum_{j=1}^N \left( \frac{1}{N} \nabla_\theta \log \pi_{i,j} \right) \\
    &\quad \times ( N ) \left( \frac{\kappa_i}{N(1-\gamma)} \hat{A}_{i,j} \right) \\
    &= \kappa_i \left[ \frac{1}{N(1-\gamma)} \sum_{j=1}^N \nabla_\theta \log \pi_{i,j} \hat{A}_{i,j} \right] \\
    &= \kappa_i \hat{\vg}_i.
\end{aligned}
\end{equation*}
Substituting this back into the parameter update (Equation \ref{eq:supp_update}) using Equation \ref{eq:supp_gain_alternative}:
\begin{equation*}
    \vw^i_{\mathrm{KPG}} = \mK_i \rve_i = \mP_i (\mH_i^\top \mR_i^{-1} \rve_i) = \mP_i (\kappa_i \hat{\vg}_i) = \kappa_i \mP_i \hat{\vg}_i.
\end{equation*}
This completes the proof.
\end{proof}

We formally state the unbiasedness and boundedness properties of the estimators.

\begin{lemma}[Estimator Properties]\label{lem:estimator-properties}

Under Assumptions~\ref{assump:bounded-reward}, \ref{assump:score-regularity} and \ref{assump:sampling}, $\|\nabla J(\vtheta)\| \le \frac{2G_{\max} R_{\max}}{(1-\gamma)^2}$ for all $\vtheta$, and the mini-batch estimators are unbiased: $\E_{i-1}[\hat{\vg}_i] = \nabla J(\vtheta_{i-1})$ and $\E_{i-1}[\hat{\mF}_i] = \mF_\rho(\vtheta_{i-1})$.

\end{lemma}
\begin{proof}

By the policy gradient theorem (main paper, Equation (1)), $\|\nabla J(\vtheta)\|\le(1-\gamma)^{-1}G_{\max}\sup|A^{\pi_\theta}|\le 2G_{\max}R_{\max}/(1-\gamma)^2$, using $|A^{\pi_\theta}|\le 2R_{\max}/(1-\gamma)$. Unbiasedness follows from the policy gradient theorem, the definition of $\mF_\rho$ and Assumption~\ref{assump:sampling}.

\end{proof}

\begin{lemma}[Mini-Batch Estimator Variance Bound]\label{lem:minibatch-variance-supp}

Under Assumptions~\ref{assump:bounded-reward}, \ref{assump:score-regularity} and \ref{assump:sampling}, $\E_{i-1}[\|\hat{\vg}_i - \nabla J(\vtheta_{i-1})\|^2] \leq \frac{\sigma_{PG}^2}{N}$ and $\E_{i-1}[\|\hat{\mF}_i - \mF_\rho(\vtheta_{i-1})\|_F^2] \leq \frac{\sigma_F^2}{N}$.

\end{lemma}
\begin{proof}
    Since the samples in the mini-batch of size $N$ are drawn independently, the variance of the sample mean scales inversely with $N$. Let $\rvx_j$ be a single-sample realization of the gradient estimator such that $\hat{\vg}_i = \frac{1}{N} \sum_{j=1}^N \rvx_j$. Because the score and advantage are bounded, $\|\rvx_j\|$ is bounded by a constant $C$.
    \begin{align*}
        \E_{i-1}[\|\hat{\vg}_i - \nabla J(\vtheta_{i-1})\|^2] \negthinspace &= \negthinspace \frac{1}{N^2} \E_{i-1} \negthinspace \negthinspace \negthinspace \left[ \left\| \sum_{j=1}^N (\rvx_j - \E[\rvx_j]) \right\|^2 \right] \nonumber \\
        &= \frac{1}{N^2} \sum_{j=1}^N \E_{i-1} [\|\rvx_j - \E[\rvx_j]\|^2] \nonumber \\
        &\le \frac{1}{N^2} (N \cdot C^2) = \frac{C^2}{N}.
    \end{align*}
    Setting $\sigma_{PG}^2 = C^2$ concludes the proof for the gradient. 
    The proof for $\hat{\mF}_i$ follows identically in the Frobenius norm, since each sample's term is bounded by $G_{\max}^2$.
\end{proof}

\begin{lemma}[Preconditioner Tracking Error Bound]\label{lem:unified-tracking-supp}

Suppose Assumptions~\ref{assump:bounded-reward}--\ref{assump:sampling} hold and $\lambda_i=\lambda$. For \kpgcolor{KPG}, the normalized precision $\tilde{\mP}_i^{-1}=\lambda\mP_i^{-1}=\bar{\mF}_i$ tracks $\mM=\mF_\rho$, with $L_M=L_F$ and $\sigma_M^2=\sigma_F^2$. With $\vtheta_i=\vtheta_{i-1}+\bar{\eta}\vw^i$, its time-averaged tracking error satisfies:

\begin{subequations}
\begin{align*}
\frac{1}{\gI} \sum_{i=1}^{\gI} \E \! \left[\|\tilde{\mP}_i^{-1} - \mM(\vtheta_{i-1})\|_F^2 \! \right] \!
\leq \! \frac{2 \E\left[\|\tilde{\mP}_0^{-1} \! - \! \mM(\vtheta_0)\|_F^2\right]}{\gI \lambda} \\
+ \frac{4 L_M^2 \bar{\eta}^2}{\lambda^2} \left( \frac{1}{\gI} \sum_{i=1}^{\gI} \E\left[\|\vw^i\|^2\right] \right) + \frac{2 \lambda \sigma_M^2}{N}.&
\end{align*}
\end{subequations}
\end{lemma}

\begin{proof}
    By Equation~(\ref{eq:normalized-precision}),
    \begin{equation*}
        \tilde{\mP}_i^{-1} = (1-\lambda) \tilde{\mP}_{i-1}^{-1} + \lambda \hat{\mM}_i,
    \end{equation*}
    where $\hat{\mM}_i=\hat{\mF}_i$ is an unbiased estimator of $\mM(\vtheta_{i-1})=\mF_\rho(\vtheta_{i-1})$ (Lemma~\ref{lem:estimator-properties}). 
    
    
    We define the tracking error at step $i$ as $\Delta_i = \tilde{\mP}_i^{-1} - \mM(\vtheta_{i-1})$, and explicitly define the initial boundary error as $\Delta_0 = \tilde{\mP}_0^{-1} - \mM(\vtheta_0)$. Expanding the recursive update rule and strategically subtracting the true target matrix, for $i \ge 2$, we group the terms into a previous error component, a parameter drift component, and an estimation noise component:
    \begin{equation*}
    \begin{aligned}
        \Delta_i &= (1 - \lambda) \Delta_{i-1} \\
        &\quad + (1 - \lambda) \big( \mM(\vtheta_{i-2}) - \mM(\vtheta_{i-1}) \big) \\
        &\quad + \lambda \big( \hat{\mM}_i - \mM(\vtheta_{i-1}) \big).
    \end{aligned}
    \end{equation*}
    Crucially, for the initial step $i=1$, the parameter drift term evaluates exactly to zero:
    \begin{equation*}
        \Delta_1 = (1-\lambda)\Delta_0 + \lambda(\hat{\mM}_1 - \mM(\vtheta_0)).
    \end{equation*}

    We evaluate the squared Frobenius norm, $\|\cdot\|_F^2$, and take the expectation $\E_{i-1}$ conditioned on the history up to step $i-1$. Because $\hat{\mM}_i$ is an unbiased estimator ($\E_{i-1}[\hat{\mM}_i] = \mM(\vtheta_{i-1})$), the cross-terms formed by the inner product between the deterministic components and the zero-mean noise vanish:
    \begin{equation*}
    \begin{aligned}
        \E_{i-1}\left[\|\Delta_i\|_F^2\right] =& \Big\| (1 - \lambda) \Delta_{i-1} \\
        \qquad &+ (1 - \lambda) \big( \mM(\vtheta_{i-2}) - \mM(\vtheta_{i-1}) \big) \Big\|_F^2 \\
        \quad &+ \lambda^2 \E_{i-1}\left[\| \hat{\mM}_i - \mM(\vtheta_{i-1}) \|_F^2\right].
    \end{aligned}
    \end{equation*}

    To bound the first term on the right-hand side, we apply Young's Inequality for matrices, $\|\mA+\mB\|_F^2 \leq (1+\alpha)\|\mA\|_F^2 + (1+1/\alpha)\|\mB\|_F^2$, letting $\mA = (1-\lambda)\Delta_{i-1}$ and $\mB = (1-\lambda)(\mM(\vtheta_{i-2}) - \mM(\vtheta_{i-1}))$. 
    
    By parameterizing the inequality with $\alpha = \frac{\lambda}{2(1-\lambda)}$, we perfectly balance the contraction and the drift. For the error term $\mA$, the coefficient becomes $(1+\alpha)(1-\lambda)^2 = 1 - \frac{3\lambda}{2} + \frac{\lambda^2}{2}$, which is strictly bounded by $1 - \frac{\lambda}{2}$ since $\lambda \in (0, 1)$. For the drift term $\mB$, the coefficient becomes $(1+1/\alpha)(1-\lambda)^2 = \frac{2-\lambda}{\lambda}(1-\lambda)^2 \leq \frac{2}{\lambda}$. 

    Applying these bounds, along with the Lipschitz continuity of the target matrix ($\|\mM(\vtheta_{i-2}) - \mM(\vtheta_{i-1})\|_F^2 \leq L_M^2 \|\vtheta_{i-1} - \vtheta_{i-2}\|^2$), we obtain the one-step inequality for $i \ge 2$:
    \begin{equation*}
    \begin{aligned}
        \E_{i-1}\left[\|\Delta_i\|_F^2\right] &\leq \left(1 - \frac{\lambda}{2}\right) \|\Delta_{i-1}\|_F^2 \\
        &\quad + \frac{2 L_M^2}{\lambda} \|\vtheta_{i-1} - \vtheta_{i-2}\|^2 \\
        &\quad + \lambda^2 \E_{i-1}\left[\| \hat{\mM}_i - \mM(\vtheta_{i-1}) \|_F^2\right].
    \end{aligned}
    \end{equation*}

    Taking the full expectation, we substitute the parameter step length $\|\vtheta_{i-1} - \vtheta_{i-2}\|^2 = \bar{\eta}^2 \|\vw^{i-1}\|^2$. Furthermore, we bound the estimator variance using $\E[\|\hat{\mM}_i - \mM(\vtheta_{i-1})\|_F^2] \leq \sigma_M^2 / N$. Summing the inequality from $i=1$ to $\gI$, the drift term only exists for $i \ge 2$, allowing an index shift: $\sum_{i=2}^\gI \|\vw^{i-1}\|^2 = \sum_{j=1}^{\gI-1} \|\vw^j\|^2 \leq \sum_{i=1}^\gI \|\vw^i\|^2$. This yields:
    \begin{equation*}
    \begin{aligned}
        \sum_{i=1}^\gI \E\left[\|\Delta_i\|_F^2\right] &\leq \sum_{i=1}^\gI \left(1 - \frac{\lambda}{2}\right) \E\left[\|\Delta_{i-1}\|_F^2\right] \\
        &\quad + \frac{2 L_M^2 \bar{\eta}^2}{\lambda} \sum_{i=1}^\gI \E\left[\|\vw^i\|^2\right] + \gI \lambda^2 \frac{\sigma_M^2}{N}.
    \end{aligned}
    \end{equation*}

    We separate the sums to isolate the boundary terms: $\sum_{i=1}^\gI \E[\|\Delta_i\|_F^2] = \E[\|\Delta_\gI\|_F^2] + \sum_{i=1}^{\gI-1} \E[\|\Delta_i\|_F^2]$. Subtracting $\sum_{i=1}^{\gI-1} \E\left[\|\Delta_i\|_F^2\right]$ from both sides leaves:
    \begin{equation}
    \begin{aligned}
        &\E\left[\|\Delta_\gI\|_F^2\right] + \frac{\lambda}{2} \sum_{i=1}^{\gI-1} \E\left[\|\Delta_i\|_F^2\right] \\
        &\quad \leq \left(1-\frac{\lambda}{2}\right)\E\left[\|\Delta_0\|_F^2\right] \\
        &\qquad + \frac{2 L_M^2 \bar{\eta}^2}{\lambda} \sum_{i=1}^\gI \E\left[\|\vw^i\|^2\right] + \gI \lambda^2 \frac{\sigma_M^2}{N}.
    \end{aligned}
    \end{equation}

    To form a complete summation from $i=1$ to $\gI$ on the left-hand side, we borrow $\frac{\lambda}{2} \E[\|\Delta_\gI\|_F^2]$ from the isolated $\E[\|\Delta_\gI\|_F^2]$ term. This leaves a positive remainder of $(1-\frac{\lambda}{2})\E[\|\Delta_\gI\|_F^2]$, which we logically discard to relax the inequality. We additionally upper-bound $(1-\frac{\lambda}{2})\E[\|\Delta_0\|_F^2]$ by $\E[\|\Delta_0\|_F^2]$. This gives:
    \begin{equation*}
    \begin{aligned}
        \frac{\lambda}{2} \sum_{i=1}^\gI \E\left[\|\Delta_i\|_F^2\right] &\leq \E\left[\|\Delta_0\|_F^2\right] + \gI \lambda^2 \frac{\sigma_M^2}{N} \\
        &\quad + \frac{2 L_M^2 \bar{\eta}^2}{\lambda} \sum_{i=1}^\gI \E\left[\|\vw^i\|^2\right].
    \end{aligned}
    \end{equation*}

    Dividing the entire inequality by $\frac{\gI \lambda}{2}$ yields the exact time-averaged tracking error bound stated in the lemma.
\end{proof}


\begin{lemma}[Stationary Convergence of \koalacolor{KOALA} and \kpgcolor{KPG}]\label{lem:stationary-convergence-supp}
Suppose Assumptions~\ref{assump:bounded-reward}, \ref{assump:score-regularity}, \ref{assump:sampling} and \ref{assump:posterior-covariance-supp} hold, and write the iterates of Algorithm 1 as $\vtheta_i=\vtheta_{i-1}+\bar{\eta}\,\tilde{\mP}_i\hat{\vg}_i$ with a constant effective step size $\bar{\eta}\le\alpha/(4L\beta^2)$ ($\bar{\eta}=\kappa\lambda$ for KPG and $\bar{\eta}=\lambda\epsilon$ for KOALA). With $\Delta_J=J(\pi^\star)-J(\vtheta_0)$ and $L$ the smoothness constant of Equation~(\ref{eq:objective-smoothness}),
\begin{equation*}
\frac{1}{\gI} \sum_{i=1}^{\gI} \E\left[\|\nabla J(\vtheta_{i-1})\|^2\right] \le \frac{4\Delta_J}{\alpha\bar{\eta}\gI}+\frac{3\beta\sigma_{PG}^2}{\alpha N}.
\end{equation*}
For KPG, $\gI=\gO(\varepsilon^{-1})$ and $N=\gO(\varepsilon^{-1})$ make the right-hand side $\gO(\varepsilon)$.
\end{lemma}
\begin{proof}
The matrix $\tilde{\mP}_i$ depends on the current batch, so we do not take its expectation separately; we bound the relevant terms pathwise. Fix $i$ and write $\vg=\nabla J(\vtheta_{i-1})$, $\bm{\xi}=\hat{\vg}_i-\vg$ and $\vw^i=\tilde{\mP}_i(\vg+\bm{\xi})$. By smoothness,
\begin{equation*}
J(\vtheta_i)\ge J(\vtheta_{i-1})+\bar{\eta}\,\vg^\top\tilde{\mP}_i(\vg+\bm{\xi})-\frac{L\bar{\eta}^2}{2}\,\|\tilde{\mP}_i(\vg+\bm{\xi})\|^2 .
\end{equation*}
Since $(\vg+\bm{\xi})^\top\tilde{\mP}_i(\vg+\bm{\xi})\ge0$, we have $\vg^\top\tilde{\mP}_i\bm{\xi}\ge-\frac12\vg^\top\tilde{\mP}_i\vg-\frac12\bm{\xi}^\top\tilde{\mP}_i\bm{\xi}$, hence, by Assumption~\ref{assump:posterior-covariance-supp},
\begin{equation*}
\vg^\top\tilde{\mP}_i(\vg+\bm{\xi})\ge\tfrac12\vg^\top\tilde{\mP}_i\vg-\tfrac12\bm{\xi}^\top\tilde{\mP}_i\bm{\xi}\ge\tfrac{\alpha}{2}\|\vg\|^2-\tfrac{\beta}{2}\|\bm{\xi}\|^2 .
\end{equation*}
Also $\|\tilde{\mP}_i(\vg+\bm{\xi})\|^2\le2\beta^2\|\vg\|^2+2\beta^2\|\bm{\xi}\|^2$. Therefore
\begin{equation*}
\begin{gathered}
J(\vtheta_i)\ge J(\vtheta_{i-1})+\varphi\|\vg\|^2-\psi\|\bm{\xi}\|^2,\\
\varphi=\tfrac{\bar{\eta}\alpha}{2}-L\bar{\eta}^2\beta^2,\qquad \psi=\tfrac{\bar{\eta}\beta}{2}+L\bar{\eta}^2\beta^2 .
\end{gathered}
\end{equation*}
The step-size condition gives $L\bar{\eta}^2\beta^2\le\bar{\eta}\alpha/4$, so $\varphi\ge\bar{\eta}\alpha/4$ and, since $\alpha\le\beta$, $\psi\le\frac34\bar{\eta}\beta$. Only $\bm{\xi}$ is random given the past, and $\E_{i-1}\|\bm{\xi}\|^2\le\sigma_{PG}^2/N$ (Lemma~\ref{lem:minibatch-variance-supp}). Taking expectations, summing over $i=1,\dots,\gI$ and using $J(\vtheta_\gI)\le J(\pi^\star)$,
\begin{equation*}
\varphi\sum_{i=1}^{\gI}\E\|\nabla J(\vtheta_{i-1})\|^2\le\Delta_J+\gI\,\psi\,\frac{\sigma_{PG}^2}{N},
\end{equation*}
and dividing by $\varphi\gI$ gives the claim.
\end{proof}
The pathwise argument costs a fixed fraction of the noise, $\frac{\beta}{2}\|\bm{\xi}\|^2$, whatever the step size, so the variance term shrinks only with $N$. This suits KPG, whose batch grows with the accuracy and whose constants $\alpha,\beta$ do not degrade with $N$. For KOALA the analysis keeps $N$ fixed, so the section Global Convergence of KOALA separates $\tilde{\mP}_i$ from the current batch exactly instead.

\section{Proof of Theorem 1 for KPG}
\label{sec:supp-kpg-proof}
We prove the KPG part of Theorem 1 of the main paper. Write KPG as $\vtheta_i=\vtheta_{i-1}+\bar{\eta}\,\vw^i$ with $\vw^i=\tilde{\mP}_i\hat{\vg}_i$, $\tilde{\mP}_i=\mP_i/\lambda$ and $\bar{\eta}=\kappa\lambda$ (Lemma~\ref{lem:effective_directions_supp}), let $\vw^i_\star=\mF_\rho^{-1}(\vtheta_{i-1})\nabla J(\vtheta_{i-1})$, and take $N=\gO(\varepsilon^{-2})$ and $\gI=\gO(\varepsilon^{-1})$ with $\lambda$ and $\bar{\eta}\le\alpha/(4L\beta^2)$ fixed. Proposition 1 of the main paper bounds the gap by $\sqrt{\varepsilon_{\mathrm{bias}}}/(1-\gamma)$ plus three terms, which we bound in turn. Throughout, $\mathcal{E}=\frac{1}{\gI}\sum_{i=1}^{\gI}\E\|\nabla J(\vtheta_{i-1})\|^2$; by Lemma~\ref{lem:stationary-convergence-supp}, $\mathcal{E}\le\gO(1/\gI)+\gO(1/N)=\gO(\varepsilon)$.

\paragraph{KL term.} $D_0/(\bar{\eta}\gI)=\gO(1/\gI)=\gO(\varepsilon)$, where $D_0$ is the expected KL divergence from $\pi^\star$ to the initial policy.

\paragraph{Update-norm term.} Since $\|\tilde{\mP}_i\|_2\le\beta$ (Assumption~\ref{assump:posterior-covariance-supp}) and $\E_{i-1}\|\hat{\vg}_i\|^2\le\|\nabla J(\vtheta_{i-1})\|^2+\sigma_{PG}^2/N$ (Lemma~\ref{lem:minibatch-variance-supp}),
\begin{equation*}
\frac{M\bar{\eta}}{2\gI}\sum_{i=1}^{\gI}\E\|\vw^i\|^2\le\frac{M\bar{\eta}\beta^2}{2}\Big(\mathcal{E}+\frac{\sigma_{PG}^2}{N}\Big)=\gO(\varepsilon).
\end{equation*}

\paragraph{Mismatch term.} By Jensen's inequality, $\|\E_{i-1}[\vw^i]-\vw^i_\star\|\le\E_{i-1}\|\vw^i-\vw^i_\star\|$, and the triangle inequality gives
\begin{equation*}
\|\vw^i-\vw^i_\star\|\le\|\tilde{\mP}_i\|_2\,\|\hat{\vg}_i-\nabla J\|+\big\|(\tilde{\mP}_i-\mF_\rho^{-1})\nabla J\big\| ,
\end{equation*}
with $\nabla J$ and $\mF_\rho$ evaluated at $\vtheta_{i-1}$. The first part has expectation at most $\beta\sigma_{PG}/\sqrt N=\gO(\varepsilon)$ for $N=\gO(\varepsilon^{-2})$. For the second, $\mA^{-1}-\mB^{-1}=\mA^{-1}(\mB-\mA)\mB^{-1}$ gives
\begin{equation*}
\big\|(\tilde{\mP}_i-\mF_\rho^{-1})\nabla J\big\|\le\frac{\beta}{\mu_F}\,\|\tilde{\mP}_i^{-1}-\mF_\rho\|_F\,\|\nabla J\| ,
\end{equation*}
and the Cauchy--Schwarz inequality over iterations and randomness gives
\begin{equation*}
\begin{aligned}
&\frac{1}{\gI}\sum_{i=1}^{\gI}\E\big[\|\tilde{\mP}_i^{-1}-\mF_\rho\|_F\|\nabla J\|\big]\\
&\quad\le\sqrt{\frac{1}{\gI}\sum_{i=1}^{\gI}\E\|\tilde{\mP}_i^{-1}-\mF_\rho\|_F^2}\;\sqrt{\mathcal{E}} .
\end{aligned}
\end{equation*}
By Lemma~\ref{lem:unified-tracking-supp}, the tracking error is at most $\frac{2\E\|\tilde{\mP}_0^{-1}-\mF_\rho(\vtheta_0)\|_F^2}{\gI\lambda}+\frac{4L_F^2\bar{\eta}^2}{\lambda^2}\beta^2\big(\mathcal{E}+\frac{\sigma_{PG}^2}{N}\big)+\frac{2\lambda\sigma_F^2}{N}=\gO(\varepsilon)$, so the product is $\gO(\sqrt{\varepsilon})\cdot\gO(\sqrt{\varepsilon})=\gO(\varepsilon)$, and the mismatch term, multiplied by $G_{\max}$, is $\gO(\varepsilon)$.

\paragraph{Conclusion.} All three terms are $\gO(\varepsilon)$, so $J(\pi^\star)-\frac{1}{\gI}\sum_{i=1}^{\gI}\E[J(\vtheta_{i-1})]\le\sqrt{\varepsilon_{\mathrm{bias}}}/(1-\gamma)+\gO(\varepsilon)$ with $N\cdot\gI=\gO(\varepsilon^{-3})$ samples. The constants hidden in $\gO(\cdot)$ contain $\alpha$ and $\beta$, which is why Theorem 1 requires them to be independent of $\varepsilon$. \qed

\section{Global Convergence of KOALA}
\label{sec:supp-koala}
This section proves the KOALA part of Theorem 1 of the main paper. It differs from the KPG proof only in the direction-mismatch term of Proposition 1.

\paragraph{Why the KPG argument does not apply.} KPG's mismatch is small because its normalized precision tracks the Fisher matrix (Lemma~\ref{lem:unified-tracking-supp}). KOALA's normalized precision averages $\hat{\vg}_i\hat{\vg}_i^\top$, whose expectation at a fixed policy is $\mM_N=\nabla J\nabla J^\top+\bm{\Sigma}/N$, with $\bm{\Sigma}$ the covariance of one sample's gradient term (main paper, KOALA's population target). For a unit vector $\vv\perp\nabla J$, $\vv^\top\mM_N\vv=\vv^\top\bm{\Sigma}\vv/N$, so for $n\ge2$ the eigenvalues of $\mM_N$ orthogonal to the gradient shrink like $1/N$ and no bound on $\mM_N^{-1}$ that is uniform in $N$ exists. A tracking argument that lets $N$ grow therefore cannot be used. Instead we follow the argument \citet{liu2020improved} use for vanilla policy gradient, whose direction $\nabla J$ is not the NPG direction either: we bound the mismatch by a constant times $\|\nabla J\|$, keep $N$ fixed, as in the fixed-batch analysis of vanilla policy gradient by \citet{yuan2022general}, and drive the average squared gradient to $\gO(\varepsilon^2)$.

\paragraph{Setting.} Within a run, $\lambda$, $R$ and the target decrement $\epsilon$ are constant. By Lemma~\ref{lem:effective_directions_supp}, KOALA's update is $\vtheta_i=\vtheta_{i-1}+\bar{\eta}\,\vw^i$ with $\vw^i=\tilde{\mP}_i\hat{\vg}_i$, $\bar{\eta}=\lambda\epsilon$ and $\tilde{\mP}_i=\mP_i/(\lambda R)$, and Equation~(\ref{eq:normalized-precision}) gives $\tilde{\mP}_i^{-1}=(1-\lambda)\tilde{\mP}_{i-1}^{-1}+\lambda\hat{\vg}_i\hat{\vg}_i^\top$. Each increment has rank at most one, but the initial term keeps the weight $(1-\lambda)^i>0$, so for $\tilde{\mP}_0\succ0$ the precision is positive definite at every iteration, and Lemma~\ref{lem:cov-lower} gives $\tilde{\mP}_i\succeq\alpha\mI_n$ with $\alpha=1/\max\{\lambda_{\max}(\tilde{\mP}_0^{-1}),B^2\}$. The theorem compares runs whose $\lambda$ shrinks with the accuracy, so the upper bound must hold with one constant across them.

\begin{assumption}[Uniform Covariance Bound for KOALA]\label{assump:koala-uniform}
Consider runs with the same $N$, $R$, $\vtheta_0$ and normalized initial covariance $\tilde{\mP}_0=\mC_0$ (raw $\mP_0=\lambda R\,\mC_0$), in which $\bar{\eta}$, $\lambda$ and $\gI$ depend on the target accuracy. Almost surely, $\tilde{\mP}_i\preceq\beta\mI_n$ for every run and every $i$, with one accuracy-independent constant $\beta$.
\end{assumption}
\noindent The initial covariance is set in normalized form because a fixed raw $\mP_0$ would make $\tilde{\mP}_0=\mP_0/(\lambda R)$ grow like $1/\lambda$.

\begin{theorem}[Global Convergence of KOALA]\label{thm:koala-supp}
Suppose Assumptions~\ref{assump:bounded-reward}--\ref{assump:sampling} and \ref{assump:koala-uniform} hold, together with the bias condition of Proposition 1 (main paper), constant $R$, a fixed batch size $N$ and $D_0=\E_{\rvs\sim d^{\pi^\star}_\rho}[D_{\mathrm{KL}}(\pi^\star(\cdot\mid\rvs)\,\|\,\pi_{\theta_0}(\cdot\mid\rvs))]<\infty$. For $\varepsilon\in(0,1]$ choose
\begin{equation*}
\bar{\eta}=c_1\varepsilon^2,\qquad \lambda=c_2\varepsilon,\qquad \gI=\lceil c_3\varepsilon^{-4}\rceil ,
\end{equation*}
with $c_3>0$, $0<c_1\le\alpha/(8L\beta^2)$ and $0<c_2\le\min\{\tfrac12,1/(4\beta B^2)\}$ (so the target decrement is $\epsilon=\bar{\eta}/\lambda=(c_1/c_2)\varepsilon$). Then, with $\kappa_{\mathrm{struct}}=2\beta+1/\mu_F$,
\begin{equation*}
\begin{gathered}
\frac{1}{\gI}\sum_{i=1}^{\gI}\E\|\nabla J(\vtheta_{i-1})\|^2\le C_1\varepsilon^2,\\
J(\pi^\star)-\frac{1}{\gI}\sum_{i=1}^{\gI}\E[J(\vtheta_{i-1})]\le\frac{\sqrt{\varepsilon_{\mathrm{bias}}}}{1-\gamma}+C_2\varepsilon ,
\end{gathered}
\end{equation*}
using $N\cdot\gI=\gO(\varepsilon^{-4})$ samples. The constants $C_1,C_2$, given in Step 4, do not depend on $\varepsilon$.
\end{theorem}

\begin{proof}
Write $\sigma=\sigma_{PG}$, and evaluate $\nabla J$ and $\mF_\rho$ at $\vtheta_{i-1}$.

\paragraph{Step 1: decomposition.} Proposition 1 of the main paper gives
\begin{equation*}
\begin{aligned}
&J(\pi^\star)-\frac{1}{\gI}\sum_{i=1}^{\gI}\E[J(\vtheta_{i-1})]\le\frac{\sqrt{\varepsilon_{\mathrm{bias}}}}{1-\gamma}+\frac{D_0}{\bar{\eta}\gI}\\
&\quad+\frac{M\bar{\eta}}{2\gI}\sum_{i=1}^{\gI}\E\|\vw^i\|^2\\
&\quad+\frac{G_{\max}}{\gI}\sum_{i=1}^{\gI}\E\big\|\E_{i-1}[\vw^i]-\mF_\rho^{-1}\nabla J\big\| .
\end{aligned}
\end{equation*}
The conditional mean in the last term matters with a fixed batch: the fixed-batch noise does not vanish as the accuracy improves, and it enters only the step-size term, where the small step controls it.

\paragraph{Step 2: the mismatch.} The covariance $\tilde{\mP}_i$ contains the current batch, so we separate it. Let $\tilde{\mP}_{i|i-1}=\tilde{\mP}_{i-1}/(1-\lambda)$; it depends only on the past and, for $\lambda\le\frac12$, satisfies $\alpha\mI_n\preceq\tilde{\mP}_{i|i-1}\preceq2\beta\mI_n$. Since $\tilde{\mP}_i^{-1}=\tilde{\mP}_{i|i-1}^{-1}+\lambda\hat{\vg}_i\hat{\vg}_i^\top$, the Sherman--Morrison formula gives
\begin{equation*}
\begin{gathered}
\tilde{\mP}_i\hat{\vg}_i=s_i\,\tilde{\mP}_{i|i-1}\hat{\vg}_i,\\
s_i=\frac{1}{1+\lambda\,\hat{\vg}_i^\top\tilde{\mP}_{i|i-1}\hat{\vg}_i}\in\Big[\frac23,1\Big],
\end{gathered}
\end{equation*}
where the range uses $\lambda\le1/(4\beta B^2)$; $s_i$ lies in an interval of length at most $2\lambda\beta B^2$. Write $\hat{\vg}_i=\nabla J+\bm{\xi}_i$ with $\E_{i-1}[\bm{\xi}_i]=\bm{0}$ and $\E_{i-1}\|\bm{\xi}_i\|^2\le\sigma^2/N$ (Lemma~\ref{lem:minibatch-variance-supp}), and set $\bar{s}_i=\E_{i-1}[s_i]$ and $\ve_i=\tilde{\mP}_{i|i-1}\E_{i-1}[(s_i-\bar{s}_i)\bm{\xi}_i]$. The conditional standard deviation of $s_i$ is at most half its range, $\lambda\beta B^2$, so the Cauchy--Schwarz inequality gives
\begin{equation*}
\begin{gathered}
\E_{i-1}[\vw^i]=\bar{s}_i\,\tilde{\mP}_{i|i-1}\nabla J+\ve_i,\\
\|\ve_i\|\le\frac{2\lambda\beta^2B^2\sigma}{\sqrt N} .
\end{gathered}
\end{equation*}
Up to an error of order $\lambda$, the expected direction is a matrix fixed before the batch applied to the true gradient. With $\|\bar{s}_i\tilde{\mP}_{i|i-1}\|_2\le2\beta$ and $\|\mF_\rho^{-1}\|_2\le1/\mu_F$, the triangle inequality gives
\begin{equation*}
\begin{aligned}
\big\|\E_{i-1}[\vw^i]-\mF_\rho^{-1}\nabla J\big\|&\le\Big(2\beta+\frac{1}{\mu_F}\Big)\|\nabla J\|+\|\ve_i\|\\
&=\kappa_{\mathrm{struct}}\|\nabla J\|+\|\ve_i\| .
\end{aligned}
\end{equation*}
This is the bound of \citet{liu2020improved} for vanilla policy gradient, with the preconditioner norm $2\beta$ in place of $1$.

\paragraph{Step 3: stationarity.} Smoothness gives $J(\vtheta_i)\ge J(\vtheta_{i-1})+\bar{\eta}\,\nabla J^\top\vw^i-\frac{L\bar{\eta}^2}{2}\|\vw^i\|^2$. By Step 2, $\bar{s}_i\ge\frac23$, $\tilde{\mP}_{i|i-1}\succeq\alpha\mI_n$ and Young's inequality, $\nabla J^\top\E_{i-1}[\vw^i]\ge\frac{2\alpha}{3}\|\nabla J\|^2-\|\nabla J\|\|\ve_i\|\ge\frac{\alpha}{4}\|\nabla J\|^2-\|\ve_i\|^2/\alpha$. Also $\E_{i-1}\|\vw^i\|^2\le\beta^2(\|\nabla J\|^2+\sigma^2/N)$ since $\tilde{\mP}_i\preceq\beta\mI_n$. With $\bar{\eta}\le\alpha/(8L\beta^2)$, $\frac{L\bar{\eta}^2\beta^2}{2}\le\frac{\bar{\eta}\alpha}{16}$, so
\begin{equation*}
\begin{aligned}
\E_{i-1}[J(\vtheta_i)]\ge{}& J(\vtheta_{i-1})+\frac{3\alpha\bar{\eta}}{16}\|\nabla J\|^2\\
&-\frac{\bar{\eta}}{\alpha}\|\ve_i\|^2-\frac{L\bar{\eta}^2\beta^2\sigma^2}{2N}.
\end{aligned}
\end{equation*}
Summing over $i$, using $J\le J(\pi^\star)$ and $\Delta_J=J(\pi^\star)-J(\vtheta_0)$,
\begin{equation*}
\begin{aligned}
\mathcal{E}&:=\frac{1}{\gI}\sum_{i=1}^{\gI}\E\|\nabla J(\vtheta_{i-1})\|^2\\
&\le\frac{16\Delta_J}{3\alpha\bar{\eta}\gI}+\frac{8L\beta^2\sigma^2}{3\alpha N}\,\bar{\eta}+\frac{64\beta^4B^4\sigma^2}{3\alpha^2N}\,\lambda^2 .
\end{aligned}
\end{equation*}
The three terms come from the finite horizon, the fixed-batch gradient noise and the current batch inside $\tilde{\mP}_i$.

\paragraph{Step 4: choosing the parameters.} With $\bar{\eta}=c_1\varepsilon^2$, $\lambda=c_2\varepsilon$ and $\gI\ge c_3\varepsilon^{-4}$, each term is of order $\varepsilon^2$, and $\mathcal{E}\le C_1\varepsilon^2$ with
\begin{equation*}
C_1=\frac{16\Delta_J}{3\alpha c_1c_3}+\frac{8L\beta^2\sigma^2c_1}{3\alpha N}+\frac{64\beta^4B^4\sigma^2c_2^2}{3\alpha^2N}.
\end{equation*}
By Step 2 and Jensen's inequality, the mismatch term of Step 1 is at most $G_{\max}\big(\kappa_{\mathrm{struct}}\sqrt{C_1}+2c_2\beta^2B^2\sigma/\sqrt N\big)\varepsilon$; the step-size term is at most $\frac{Mc_1\beta^2}{2}\big(C_1+\sigma^2/N\big)\varepsilon^2$; and the initial-distance term is at most $\frac{D_0}{c_1c_3}\varepsilon^2$. Since $\varepsilon\le1$, the gap is at most $\sqrt{\varepsilon_{\mathrm{bias}}}/(1-\gamma)+C_2\varepsilon$ with
\begin{equation*}
\begin{aligned}
C_2&=G_{\max}\kappa_{\mathrm{struct}}\sqrt{C_1}+\frac{2G_{\max}c_2\beta^2B^2\sigma}{\sqrt N}\\
&\quad+\frac{Mc_1\beta^2}{2}\Big(C_1+\frac{\sigma^2}{N}\Big)+\frac{D_0}{c_1c_3},
\end{aligned}
\end{equation*}
and the number of samples is $N\cdot\gI=\gO(\varepsilon^{-4})$. $C_1$ and $C_2$ contain $\beta$; they are constants because Assumption~\ref{assump:koala-uniform} gives the same $\beta$ for every $\lambda=c_2\varepsilon$.
\end{proof}

\paragraph{Remarks.} (i) Theorem~\ref{thm:koala-supp} and the KPG bound are upper bounds, compared as \citet{liu2020improved} compare vanilla policy gradient with NPG; we prove no lower bound, and sharper analyses improve the rate of vanilla policy gradient under additional conditions \citep{yuan2022general}, so whether $\gO(\varepsilon^{-4})$ is tight for KOALA is open. (ii) Assumption~\ref{assump:koala-uniform} is assumed, not proved, like Assumption~\ref{assump:posterior-covariance-supp} for KPG, and it is not established for our experimental settings. (iii) The theorem treats a constant $R$; with a running estimate $R_i$, as in our implementation, the normalized precision follows a different recursion, which we do not analyse.

\section{Derivations for the Toy Example}
\label{app:toy}


This section presents the complete derivations used in the toy-example analysis described in the
paper, covering \emph{Vanilla-PG}, \emph{Analytical-NPG}, and \emph{Empirical-NPG}.

\paragraph{Policy parameterization.}
We consider a stochastic policy represented by a one-dimensional Gaussian distribution over the action variable $\ra$,
\begin{align*}
\pi(\ra)
=
\gN(\ra\mid\mu,\sigma)
=
\frac{1}{\sqrt{2\pi}\sigma}
\exp\!\left(
-\frac{(\ra-\mu)^2}{2\sigma^2}
\right).
\end{align*}
The policy parameters are defined as
$\vtheta=(\theta_1,\theta_2)$, where
$\theta_1=\mu$ and
$\theta_2=\log\sigma$.
Expressing the standard deviation in logarithmic form guarantees that
$\sigma=\exp(\theta_2)$ remains strictly positive for every
$\theta_2\in\mathbb{R}$, thereby avoiding explicit positivity constraints during optimization.
Under this parameterization,
\begin{align*}
\pi_{\theta}(\ra)
=
\frac{1}{\sqrt{2\pi}\exp(\theta_2)}
\exp\!\left(
-\frac{(\ra-\theta_1)^2}{2\exp(2\theta_2)}
\right),
\end{align*}
whose log-density is
\begin{align*}
\log\pi_{\theta}(\ra)
=
-\log\sqrt{2\pi}
-\theta_2
-
\frac{(\ra-\theta_1)^2}{2\exp(2\theta_2)}.
\end{align*}

\paragraph{Score function.}
Taking derivatives of the log-policy with respect to the policy parameters yields
\begin{equation*}
\nabla_{\theta}\log\pi_{\theta}(\ra)
=
\begin{bmatrix}
\dfrac{\ra-\theta_1}{\exp(2\theta_2)}
\\[1.2ex]
-1+
\dfrac{(\ra-\theta_1)^2}{\exp(2\theta_2)}
\end{bmatrix},
\end{equation*}
which corresponds to the score function used throughout the derivations.

\paragraph{Vanilla policy gradient.}
Because the toy problem consists of a single decision step, the discount factor satisfies $\gamma=0$.
Consequently, the policy gradient simplifies to the REINFORCE estimator weighted by the advantage function,
\begin{equation*}
\nabla_{\theta}J(\theta)
=
\E_{\ra\sim\pi_{\theta}}
\!\left[
\nabla_{\theta}\log\pi_{\theta}(\ra)
A^{\pi_{\theta}}
\right].
\end{equation*}
Substituting the score function gives
\begin{equation*}
\nabla_{\theta}J(\theta)
=
\E_{\ra\sim\pi_{\theta}}
\begin{bmatrix}
\dfrac{\ra-\theta_1}{\exp(2\theta_2)}
A^{\pi_{\theta}}
\\[1.2ex]
\left(
-1+
\dfrac{(\ra-\theta_1)^2}{\exp(2\theta_2)}
\right)
A^{\pi_{\theta}}
\end{bmatrix}.
\end{equation*}

In practice, this expectation is approximated by Monte Carlo sampling.
For every parameter pair $(\theta_1,\theta_2)$, we generate
$N=100$ independent samples
$\ra_j\sim\pi_{\theta}$.
Each sampled action receives a reward
\[
r(\ra_j)=-(\ra_j-\ra^\star)^2+\xi_j,
\]
where
$\xi_j\sim\gN(0,1)$.
The advantage estimate is obtained by subtracting the empirical mean reward,
$A_j^{\pi_{\theta}}=r(\ra_j)-\bar r$.
The resulting Monte Carlo estimator for the vanilla policy gradient is
\begin{equation*}
\vg_{_\mathrm{VPG}}
=
\frac{1}{N}
\sum_{j=1}^{N}
\begin{bmatrix}
\dfrac{\ra_j-\theta_1}{\exp(2\theta_2)}
A_j^{\pi_{\theta}}
\\[1.2ex]
\left(
-1+
\dfrac{(\ra_j-\theta_1)^2}{\exp(2\theta_2)}
\right)
A_j^{\pi_{\theta}}
\end{bmatrix}.
\end{equation*}

\paragraph{Natural policy gradient.}
Natural policy gradient methods precondition the vanilla gradient using the inverse Fisher information matrix,
\begin{align*}
\vg_{_\mathrm{NPG}}
&=
\mF^{-1}(\theta)
\vg_{_\mathrm{VPG}},
\\
\mF(\theta)
&=
\E_{\ra\sim\pi_{\theta}}
\!\left[
\nabla_{\theta}\log\pi_{\theta}(\ra)
\nabla_{\theta}\log\pi_{\theta}(\ra)^\top
\right].
\end{align*}
Substituting the score function yields

{\scriptsize
\begin{equation*}
\mF(\vtheta) = \E_{\ra \sim \pi_{\theta}}
\begin{bmatrix}
\dfrac{(\ra-\theta_1)^2}{\exp(4\theta_2)} & \dfrac{(\ra-\theta_1)^3}{\exp(4\theta_2)} -\dfrac{(\ra-\theta_1)}{\exp(2\theta_2)} \\[1.4ex]
\dfrac{(\ra-\theta_1)^3}{\exp(4\theta_2)} -\dfrac{(\ra-\theta_1)}{\exp(2\theta_2)} & 1 - \dfrac{2(\ra-\theta_1)^2}{\exp(2\theta_2)} + \dfrac{(\ra-\theta_1)^4}{\exp(4\theta_2)}
\end{bmatrix},
\end{equation*}
}

\noindent which can be evaluated either exactly using Gaussian moments or approximated from sampled trajectories.
These two alternatives correspond to the analytical and empirical natural policy gradient methods examined in the main text.

\subsubsection*{Analytical natural policy gradient}

Evaluating each element of the Fisher matrix analytically gives

{\scriptsize
\begin{align*}
\mF_{\mathrm{A}}(\vtheta) \! = \negthickspace
\begin{bmatrix}
\E\!\left[\dfrac{(\ra-\theta_1)^2}{\exp(4\theta_2)}\right] \! & \! \E\!\left[\dfrac{(\ra-\theta_1)^3}{\exp(4\theta_2)} -\dfrac{(\ra-\theta_1)}{\exp(2\theta_2)}\right] \\[1.4ex]
\E\!\left[\dfrac{(\ra-\theta_1)^3}{\exp(4\theta_2)} -\dfrac{(\ra-\theta_1)}{\exp(2\theta_2)}\right] \negthickspace & \negthickspace \E\!\left[1 - \dfrac{2(\ra-\theta_1)^2}{\exp(2\theta_2)} + \dfrac{(\ra-\theta_1)^4}{\exp(4\theta_2)}\right]
\end{bmatrix}
\end{align*}
}
Since
$\ra\sim\gN(\theta_1,\exp(2\theta_2))$,
the centered random variable
$(\ra-\theta_1)$
is Gaussian with zero mean and variance
$\exp(2\theta_2)$.
Its required moments are
\begin{align*}
\E[\ra-\theta_1]&=0,\\
\E[(\ra-\theta_1)^2]&=\exp(2\theta_2),\\
\E[(\ra-\theta_1)^3]&=0,\\
\E[(\ra-\theta_1)^4]&=3\exp(4\theta_2).
\end{align*}
Substituting these identities into the Fisher matrix removes the off-diagonal entries and leads to
\begin{align*}
\mF_{\mathrm{A}}
=
\begin{bmatrix}
\exp(-2\theta_2)&0\\
0&2
\end{bmatrix},
\qquad
\mF_{\mathrm{A}}^{-1}
=
\begin{bmatrix}
\exp(2\theta_2)&0\\
0&1/2
\end{bmatrix}.
\end{align*}
Accordingly, the analytical natural policy gradient is computed as
\[
\vg_{_\mathrm{A-NPG}}
=
\mF_{\mathrm{A}}^{-1}
\vg_{_\mathrm{VPG}}.
\]

\subsubsection*{Empirical natural policy gradient}

Instead of evaluating the Fisher information analytically, the empirical variant approximates it using the same collection of
$N=100$
sampled actions employed to estimate the vanilla gradient:

{\scriptsize
\begin{equation*}
\mF_{\mathrm{E}}(\vtheta) \negthickspace = \negthickspace \frac{1}{N}\sum_{j=1}^{N}
\negthickspace
\begin{bmatrix}
\dfrac{(\ra_j-\theta_1)^2}{\exp(4\theta_2)} & \dfrac{(\ra_j-\theta_1)^3}{\exp(4\theta_2)} -\dfrac{(\ra_j-\theta_1)}{\exp(2\theta_2)} \\[1.4ex]
\dfrac{(\ra_j-\theta_1)^3}{\exp(4\theta_2)} \negthickspace - \negthickspace \dfrac{(\ra_j-\theta_1)}{\exp(2\theta_2)} \negthickspace & \negthickspace 1 \negthickspace - \negthickspace \dfrac{2(\ra_j-\theta_1)^2}{\exp(2\theta_2)} + \dfrac{(\ra_j-\theta_1)^4}{\exp(4\theta_2)}
\end{bmatrix} \negthickspace .
\end{equation*}
}

\noindent Because this estimate is constructed from a finite number of samples, it generally contains sampling noise and is not necessarily diagonal.
The empirical natural gradient is therefore obtained as
\[
\vg_{_\mathrm{E-NPG}}
=
\mF_{\mathrm{E}}^{-1}
\vg_{_\mathrm{VPG}}.
\]


\section{Runtime Analysis}
\label{app:time}

Table \ref{tab:time} reports the average wall-clock runtime of a single policy update for KPG, KOALA,
and three standard baselines across three MuJoCo benchmarks spanning low- (\texttt{InvertedDoublePendulum-v4}), medium- (\texttt{HalfCheetah-v4}), and high-dimensional (\texttt{Humanoid-v4}) state-action spaces.
The results are measured on the same hardware (NVIDIA A100 GPU) with the
hyperparameters reported in Table \ref{tab:hyper}.
Across all three tasks, KPG is consistently slower than KOALA: $69.73$ vs. $53.64$ ms on
\texttt{InvertedDoublePendulum-v4}, $156.89$ vs. $88.42$ ms on
\texttt{HalfCheetah-v4}, and $236.29$ vs. $180.73$ ms on
\texttt{Humanoid-v4}. The root of this gap lies in what each algorithm treats
as the measurement it feeds into the Kalman step. Both methods update the policy parameters using a Kalman filter, but they disagree on the form
of the measurement fed into that filter. KOALA first collapses the batch of measurements into a
single number by averaging, so the filter operates on this one scalar: the innovation and the
measurement noise covariance are scalar quantities, and the Kalman gain and observation matrix
are vectors. KPG, in contrast, skips the averaging step. It keeps the batch as a vector and lets
the filter act on the whole vector at once, so the innovation and measurement noise covariance
are no longer scalars but vector- and matrix-valued quantities, respectively. Filtering a scalar
is simply less computationally expensive than filtering a vector, which is why KOALA is cheaper
across every dimensionality tested.
Furthermore, both KPG and KOALA run noticeably slower than the
first-order PPO baseline and the approximate second-order K-FAC baseline. In both cases, the
Kalman filter is doing more work per iteration than these baselines require, since it explicitly
tracks and updates curvature-related quantity (the covariance matrix) rather than
relying on a cheap approximation or skipping curvature information altogether, as PPO does.

\begin{table*}
\centering
\begin{tabular}{r|c|c|c}
\toprule
\multirow{2}{*}{\textbf{Algorithm}} & \textbf{Low-Dimensional} & \textbf{Medium-Dimensional} & \textbf{High-Dimensional} \\
& \texttt{(InvertedDoublePendulum-v4)} & \texttt{(HalfCheetah-v4)} & \texttt{(Humanoid-v4)} \\ \midrule
\textbf{\kpgcolor{KPG}} & $69.73 \pm 2.13$ ms & $156.89 \pm 1.27$ ms & $236.29 \pm 1.61$ ms \\
\textbf{\koalacolor{KOALA}} & $53.64 \pm 1.38$ ms & $88.42 \pm 3.36$ ms & $180.73 \pm 2.73$ ms \\
\textbf{TRPO} & $57.28 \pm 1.88$ ms & $162.38 \pm 0.87$ ms & $253.54 \pm 2.80$ ms \\
\textbf{PPO} & $5.32 \pm 0.84$ ms & $14.99 \pm 1.23$ ms & $31.05 \pm 2.68$ ms \\
\textbf{Online-NPG} & $104.60 \pm 1.43$ ms & $219.73 \pm 1.75$ ms & $322.43 \pm 2.73$ ms \\
\textbf{K-FAC} & $28.24 \pm 0.79$ ms & $56.26 \pm 2.44$ ms & $108.64 \pm 3.03$ ms \\
\bottomrule
\end{tabular}
\caption{\textbf{Per-iteration wall-clock runtime.} Mean runtime of one policy optimization iteration on three MuJoCo continuous-control benchmarks with low-, medium-, and high-dimensional state-action spaces. Values are reported in milliseconds (ms) as mean $\pm$ standard deviation.}
\label{tab:time}
\end{table*}


\section{Hyperparameter Sensitivity Analysis}
\label{app:sensitivity}





\begin{figure*}[t]
\centerline{\includegraphics[width=\textwidth]{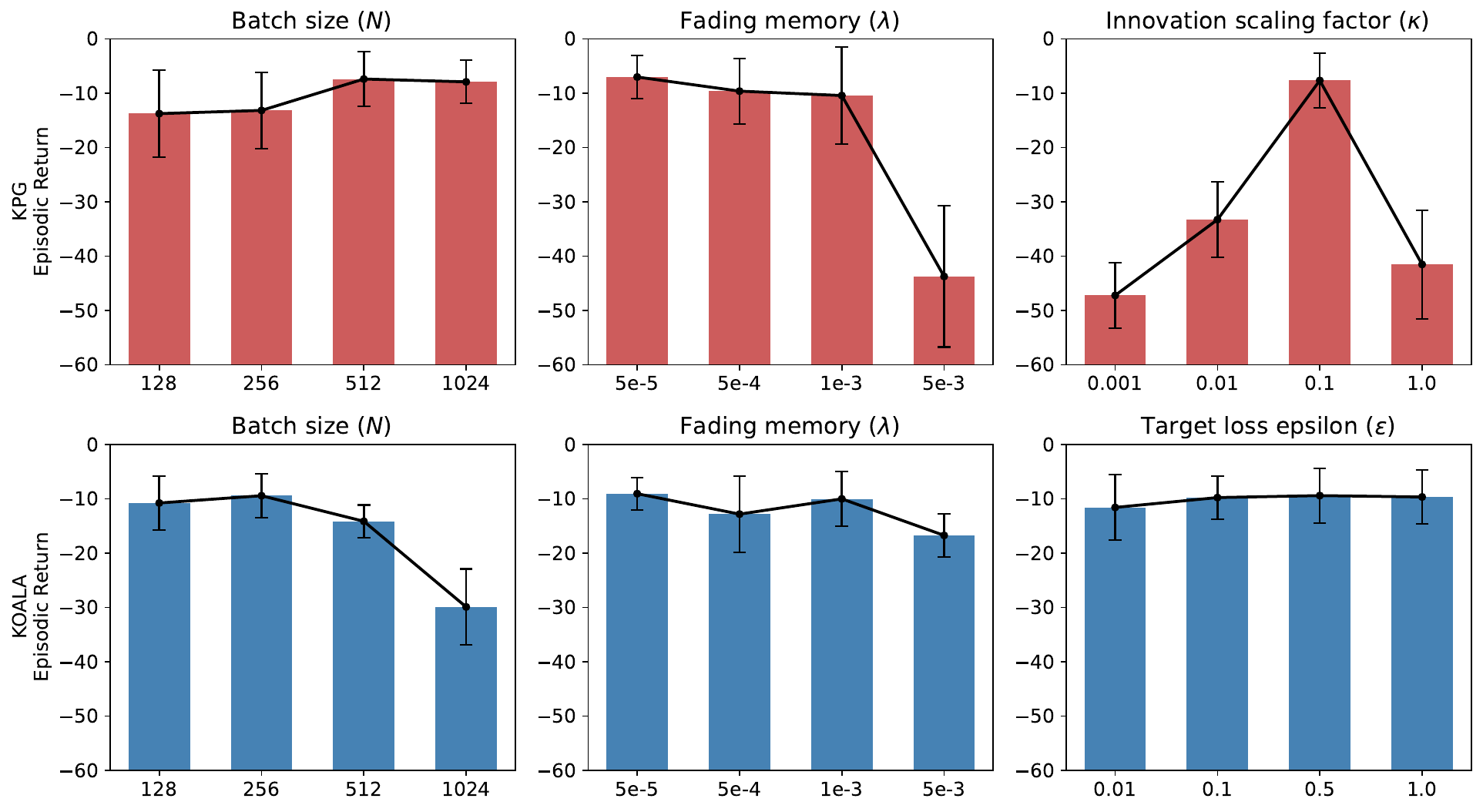}}
\caption{Comparison of the hyperparameter sensitivity of KPG (top) and KOALA (bottom) on the Reacher-v4 benchmark over 1M training steps.}
\label{fig:ablation}
\end{figure*}

Figure \ref{fig:ablation} shows a comparison of the hyperparameter sensitivity of KPG and KOALA on the \texttt{Reacher-v4} benchmark over 1M training steps.
The analyzed hyperparameters include the batch size ($N$) and fading memory factor ($\lambda$) for both algorithms, as well as the innovation scaling factor ($\kappa$) for KPG and the target loss threshold ($\epsilon$) for KOALA.
The resulting patterns are consistent
with the structural differences between the two preconditioners established
in the Theoretical Analysis section of the main paper.


\smallskip
\noindent \textbf{Batch size.} KPG improves monotonically as the batch size
grows (episodic return rising from roughly $-14$ to
$-8$). This trend follows directly from the rank
structure of the KPG observation model: since $\hat{F}_i$ is built by summing
$N$ per-sample outer products $\nabla_\theta \log \pi_{i,j} \nabla_\theta
\log \pi_{i,j}^\top$, its rank is bounded by $N$, so larger batches yield a
richer, better-conditioned estimate of the true Fisher information matrix and
push the preconditioner closer to the exact NPG direction. KOALA exhibits the
opposite trend: performance essentially degrades at larger batch sizes (down to roughly $-30$ at $N=1024$). This is expected because KOALA first collapses the batch into a
single scalar loss before forming the (always rank-one) outer
product $\hat{g}_i \hat{g}_i^\top$.
Since each iteration rolls out $N$ steps before parameter update, larger batch sizes also mean fewer updates over the fixed $1\text{M}$-step training budget. This leaves the already rank-one preconditioner even less opportunity to update the parameters.


\smallskip
\noindent \textbf{Fading memory ($\lambda$).} Both algorithms favor small
values of $\lambda$: increasing $\lambda$ degrades performance for both KPG
and KOALA, though KPG is more sensitive, which collapses sharply at
$\lambda = 5\times10^{-3}$ while KOALA degrades only mildly. Because $\lambda$
controls how aggressively past curvature information is discounted at each
step Equation (7) in the main paper, large values amplify estimation noise in the tracked preconditioner, consistent with the $2\lambda \sigma_M^2 / N$ noise term in
the tracking-error bound of Lemma \emph{Preconditioner Tracking Error Bound}.


\smallskip
\noindent \textbf{Innovation scaling factor (\kpgcolor{KPG}-specific).}
Performance is unimodal in $\kappa$, peaking at $\kappa = 0.1$ and dropping
at both extremes. Since $\kappa_i$ sets the effective step size in the
equivalent NPG update, this behaves like a standard learning-rate
trade-off: too small slows convergence, while too large causes noisy,
overshooting updates.

\smallskip
\noindent \textbf{Target loss epsilon (\koalacolor{KOALA}-specific).} 
KOALA's
performance is nearly insensitive to $\epsilon$ across the full range
tested. Since $\epsilon_i$ only rescales the innovation
$e_i = \hat{L}_i^{\text{target}} - \hat{L}_i$, and this scalar
residual is absorbed into an already rank-one precision update, its effect
on the overall update direction is minor relative to the structural
limitations of the OPG-based preconditioner itself.

\smallskip
\noindent \textbf{Summary.} Overall, the sensitivity results reinforce our main theoretical finding: KPG's performance depends mainly on hyperparameters that improve
the quality of its Fisher estimate (batch size, fading memory) and on its
effective step size ($\kappa$). KOALA, in contrast, is comparatively
insensitive to its hyperparameters, since its rank-one, reward-contaminated
curvature estimate imposes a performance ceiling that tuning alone cannot
overcome.

\section{Hyperparameters}
\label{app:hyperparameters}

\begin{table*}
\centering
\begin{tabular}{c|l|c}
\toprule
\textbf{Algorithm} & \textbf{Hyperparameter} & \textbf{Value}  \\ \midrule
\multirow{11}{*}{\textbf{\kpgcolor{KPG}}} & innovation scaling factor ($\kappa$) & $0.1$  \\
& fading memory factor ($\lambda$) & $5\times10^{-5}$  \\
& number of policy iterations ($\gI$) & $40$K  \\
& rollout steps & $32$  \\
& parallel environments & $4$  \\
& value function optimizer & \emph{Adam}  \\
& value function learning rate & $1\times10^{-4}$  \\
& value function epochs & $5$  \\
& value function number of minibatches & $4$  \\
& GAE parameter ($\lambda_\mathrm{GAE}$) & $0.95$  \\
\midrule
\multirow{5}{*}{\textbf{\koalacolor{KOALA}}} & target loss epsilon ($\epsilon$) & $0.5$  \\
& fading memory factor ($\lambda$) & $5\times10^{-5}$  \\
& mini-batch size & $320$  \\
& coefficient of value function & $0.5$  \\
& GAE parameter ($\lambda_\mathrm{GAE}$) & $0.95$  \\
\midrule
\multirow{10}{*}{\textbf{TRPO}} & KL-divergence constraint ($\delta_\mathrm{KL}$) & $0.01$  \\
& conjugate gradient iterations & $10$ \\
& conjugate gradient damping coefficient & $0.1$  \\
& rollout steps & $256$  \\
& parallel environments & $16$  \\
& value function optimizer & \emph{SGD}  \\
& value function learning rate & $0.001$  \\
& value function epochs & $4$  \\
& value function number of minibatches & $8$  \\
& GAE parameter ($\lambda_\mathrm{GAE}$) & $0.95$  \\
\midrule
\multirow{8}{*}{\textbf{PPO}} & clipping coefficient & $0.2$  \\
& optimizer & \emph{Adam}  \\
& learning rate & $3\times10^{-4}$  \\
& rollout steps & $2048$  \\
& parallel environments & $5$  \\
& optimization epochs & $10$  \\
& number of minibatches & $32$  \\
& GAE parameter ($\lambda_\mathrm{GAE}$) & $0.95$  \\
\midrule
\multirow{5}{*}{\textbf{Online-NPG}} & policy learning rate & $7\times10^{-4}$  \\
& Fisher moving average coefficient & $5\times10^{-3}$  \\
& batch size & $512$  \\
& value function learning rate & $3\times10^{-4}$  \\
& GAE parameter ($\lambda_\mathrm{GAE}$) & $0.95$  \\
\midrule
\multirow{10}{*}{\textbf{K-FAC}} & policy learning rate & $0.01$  \\
& policy optimization epochs & $4$  \\
& policy optimization number of minibatches & $8$  \\
& rollout steps & $256$  \\
& parallel environments & $32$  \\
& value function optimizer & \emph{Adam}  \\
& value function learning rate & $1\times10^{-3}$  \\
& value function epochs & $4$  \\
& value function number of minibatches & $8$  \\
& GAE parameter ($\lambda_\mathrm{GAE}$) & $0.95$  \\
\bottomrule
\end{tabular}
\caption{Hyperparameter configurations for policy optimization across the continuous-control MuJoCo benchmarks. The table reports the hyperparameter settings used by KPG, KOALA, and the baseline algorithms TRPO, PPO, Online-NPG, and K-FAC.}
\label{tab:hyper}
\end{table*}



\end{document}